\documentclass[lettersize,journal]{IEEEtran}
\usepackage{amsmath,amsfonts,amssymb}
\usepackage{algpseudocode}
\usepackage{algorithm}
\usepackage[caption=false,font=normalsize,labelfont=sf,textfont=sf]{subfig}
\usepackage{cite}
\usepackage{array,booktabs,multirow,makecell,longtable}
\usepackage{textcomp,stfloats,url,verbatim,enumitem}
\usepackage{graphicx}
\usepackage{bm,xcolor,float,placeins}
\usepackage{listings}
\usepackage{hyperref}
\hypersetup{colorlinks=true,linkcolor=blue,citecolor=blue}
\def\BibTeX{{\rm B\kern-.05em{\sc i\kern-.025em b}\kern-.08em
    T\kern-.1667em\lower.7ex\hbox{E}\kern-.125emX}}
\usepackage{balance}
\makeatletter
\def\@cite#1#2{{\color{blue}[#1\if@tempswa , #2\fi]}}
\makeatother
\begin{document}
% 标题信息
\title{FAIR-SAR-2M: A Measured-Generated Full-Aspect SAR Dataset for Automatic Target Recognition}

\author{
    Yingyan~Hou,
    Yuhong~Huang,
    Zhenghao~Lu,
    Chao~Ren,~\IEEEmembership{Member, IEEE},
    Wanxuan~Lu,
    Yixiao~Wang,~\IEEEmembership{Member, IEEE},
    Fangjie~Tan,
    Zihan~Wei,
    Hongfeng~Yu,
    Youming~Wu,
    Bing~Han,
    Xian~Sun$^*$,~\IEEEmembership{Senior Member, IEEE}
}
% \markboth{SUBMITTED TO IEEE TRANS. PATTERN ANALYSIS AND MACHINE INTELLIGENCE}%
% {Hou \MakeLowercase{\textit{et al.}}: FAIR-SAR-2M: A Measured-Generated Full-Aspect SAR Dataset for Automatic Target Recognition}

\maketitle
\begin{abstract}
Automatic target recognition (ATR) from synthetic aperture radar (SAR) is challenged by aspect-dependent scattering and incomplete angular coverage in measured datasets. Existing generative models can supplement missing observations, but semantic and angular conditions alone provide limited target-specific scattering information. We construct FAIR-SAR-2M, a measured-generated SAR target dataset with more than two million images from 23 unique target categories and full 360-degree integer-angle coverage. We further propose SAR Physical Diffusion Transformer (SPhy-DiT), which integrates structured semantic and observation conditions with measured SAR evidence. Its Adaptive Weighted Angle Encoder (AWAE) provides scattering-informed angular modulation, Physical Constraint Module (PCM) regularizes local scattering statistics, and Source-Disjoint Adaptive Exemplar Conditioning (SDAEC) introduces source-controlled measured evidence. Across five evaluation domains, SPhy-DiT reduces FID by 56.85\% on average relative to the second-best method. Generated-data augmentation improves all 72 classification configurations, while full-aspect augmentation increases the six-detector mean mAP@50 by approximately 45.2\% over narrow-angle measured-only training. These results demonstrate the value of scattering-conditioned generation and dense angular coverage for SAR ATR. The dataset is publicly available at \url{https://huggingface.co/datasets/SolrenLenira/FAIR_SAR_2M/}.
\end{abstract}
\begin{IEEEkeywords}
SAR, 360-degree dataset, multi-aspect generation, scattering-conditioned diffusion, automatic target recognition
\end{IEEEkeywords}

\section{Introduction}
\begin{figure*}[!t]
  \centering
  \includegraphics[width=\textwidth]{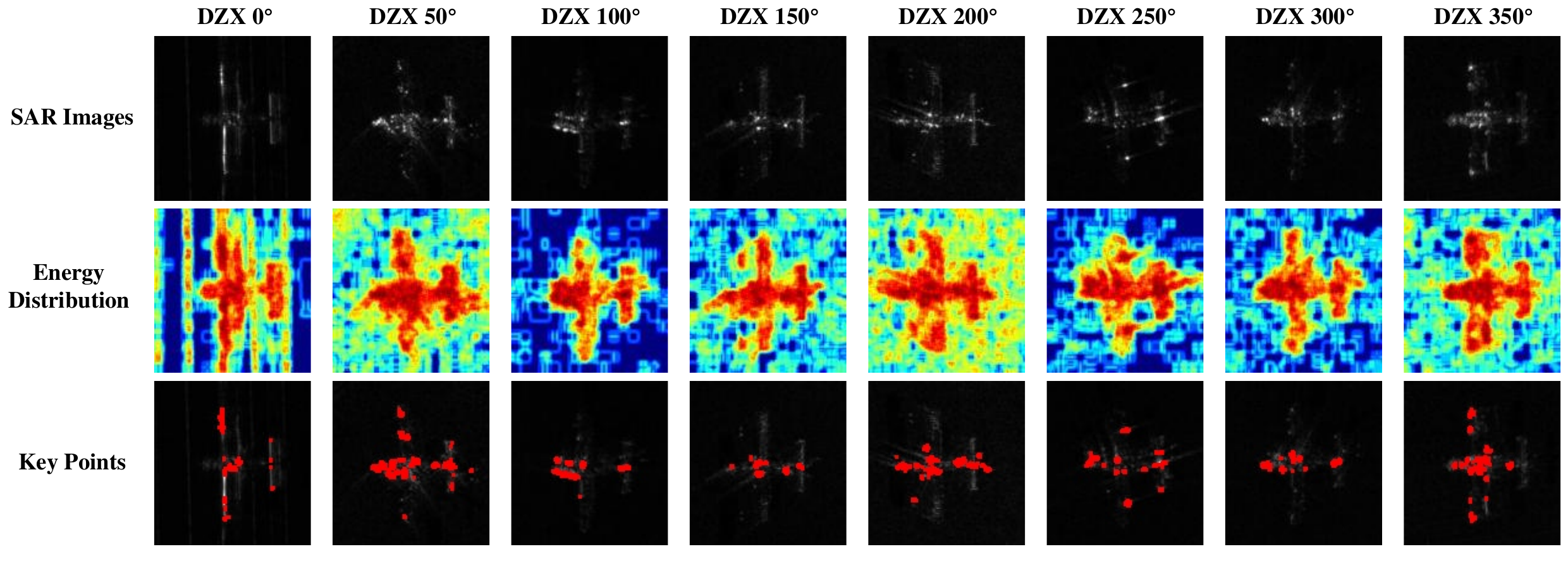}
  \caption{Aspect-dependent variation of the same SAR target. DZX denotes the Kodiak 100 aircraft, and the accompanying degree value indicates the observation angle. The data were acquired in stripmap mode using the MiniSAR R/SYA4000Ku-T1 mounted on a KWT-X6L-15 multi-rotor UAV, with right-looking observation and a 45$^\circ$ depression angle.}
  \label{fig:fig1}
\end{figure*}

\IEEEPARstart{O}{perating} independently of illumination and atmospheric conditions,
Synthetic Aperture Radar (SAR) provides robust all-weather imaging
and is widely used for target classification, detection, and recognition~\cite{ref1,ref2,rgb}.
However, coherent SAR imaging is highly sensitive to radar--target geometry,
causing the same target to exhibit markedly different scattering patterns under
small angular variations, as shown in Fig.~\ref{fig:fig1}~\cite{angle1,angle2,8207785,Wang2021MultiviewAttention,Zhang2024AdaptiveMultiview}.
Such aspect sensitivity makes broad angular coverage important for reliable
target representation learning.

Measured SAR datasets, however, often provide sparse angular sampling,
limited angular ranges, or small sample sizes because of acquisition and
observation constraints~\cite{8864096,Pulella2024Generalization,Zhang2024OptimalAzimuth,Sun2024IntegratedGeometric,Hu2024TandemSAR}.
Simulation-based data construction and simulation-to-real adaptation have been
explored to alleviate this limitation~\cite{ref38,simulate1,simulation1,simulation2,simulation3,simulation4,Ezaki2024EvaluationSimulatedSAR,He2024SARSeaSurfaceSim},
motivating generative approaches for complementing missing multi-aspect
observations.

\begin{table*}[!t]
  \centering
  \caption{Comparison of FAIR-SAR-2M with representative SAR target datasets in terms of scale, annotations, spatial resolution, target diversity, and angular coverage.}
  \label{tab:sar_dataset}
  \scriptsize
  \setlength{\tabcolsep}{4pt}
  \renewcommand{\arraystretch}{1}
  \begin{tabular*}{\textwidth}{@{\extracolsep{\fill}} l c c c c c c c c c c c}
    \toprule
    \multirow{2}{*}[-0.4em]{\textbf{SAR Dataset}} &
    \multirow{2}{*}[-0.4em]{\makecell[c]{\textbf{Released}\\\textbf{images/chips}}} &
    \multirow{2}{*}[-0.4em]{\textbf{Annotation}} &
    \multirow{2}{*}[-0.4em]{\textbf{GSD (m)}} &
    \multicolumn{3}{c}{\textbf{Target}} &
    \multicolumn{3}{c}{\textbf{Angle}} &
    \multirow{2}{*}[-0.4em]{\textbf{Venue}} &
    \multirow{2}{*}[-0.4em]{\textbf{Public}} \\
    \cmidrule(lr){5-7} \cmidrule(lr){8-10}
    & & & &
    \makecell[c]{\textbf{Num. of} \\ \textbf{instances}} &
    \makecell[c]{\textbf{Num. of} \\ \textbf{coarse types}} &
    \makecell[c]{\textbf{Num. of} \\ \textbf{classes}} &
    \textbf{Type} &
    \textbf{Span} &
    \textbf{Coverage} & & \\
    \midrule
    MSTAR~\cite{ref75} & 14,557 & - & 0.3 & 14,557 & 1 & 10 & Continuous & 0$^{\circ}{\sim}$360$^{\circ}$ & 100.00\% & AFRL'95 & \checkmark \\
    SAR-AIRcraft-1.0~\cite{ref73} & 4,368 & HBB & 1.0 & 16,463 & 1 & 7 & - & - & - & JR'23 & \checkmark \\
    OpenSARShip-2.0~\cite{ref45} & 87 & - & 20 & 34,528 & 1 & 16 & Interval & - & 42.78\% & BIGSAR'17 & \checkmark \\
    MSAR-1.0~\cite{ref55} & 28,449 & - & $\leq$1.0 & 60,396 & 4 & 4 & - & - & - & J. Radars'22 & \checkmark \\
    HR4S~\cite{refHR4S} & 1,962 & - & 3${\sim}$25 & 1,962 & 1 & 21 & Interval & - & 11.67\% & CJRS'19 & \texttimes \\
    SAR-Ship-Dataset$^{4}$~\cite{ref54} & 43,819 & HBB & 1.7${\sim}$25 & 59,535 & 1 & 1 & - & - & - & RS'19 & \checkmark \\
    SARDet-100K~\cite{ref56} & 116,598 & - & 0.1${\sim}$25 & 245,653 & 6 & 6 & - & - & - & NeurIPS'24 & \checkmark \\
    NUAAminiSAR~\cite{ref51} & - & - & 0.1 & - & 2 & 9 & Interval & - & - & NUAA'22 & \texttimes \\
    ATRNet-STAR~\cite{ref76} & 194,324 & OBB & 0.15 & 194,324 & 1 & 40 & Interval & - & 20.00\% & TPAMI'26 & \checkmark \\
    \midrule
    \textbf{FAIR-SAR-2M (Ours)} & \textbf{2,036,809} & \textbf{HBB} & \textbf{0.05${\sim}$5} & \textbf{2,036,809} & \textbf{3} & \textbf{23} & \textbf{Degree-wise} & \textbf{0$^{\circ}$--359$^{\circ}$} & \textbf{100.00\%} & - & \textbf{\checkmark} \\
    \bottomrule
  \noalign{\medskip}
  \end{tabular*}
  \parbox{\linewidth}{$^1$OBB: Oriented Bounding Box, which refers to the oriented bounding box that can rotate with the target orientation to better fit the target shape.}
  \parbox{\linewidth}{$^2$HBB: Horizontal Bounding Box, which refers to the axis-aligned horizontal bounding box that is parallel to the image coordinate axes.}
  \parbox{\linewidth}{$^3$FAIR-SAR-2M provides samples for all 360 integer-degree bins from $0^\circ$ to $359^\circ$; the sampling interval of MSTAR depends on the employed subset and acquisition sequence.}
  \parbox{\linewidth}{$^4$SAR-Ship-Dataset is constructed from 210 original SAR scenes; the table reports 43,819 released image chips.}
\end{table*}

GANs and diffusion models have achieved strong image-generation performance
in natural and remote-sensing domains~\cite{ref3,ref18,ref4,ref5,ref20,ref21,ref22,ref23},
but multi-aspect SAR synthesis cannot be determined by semantic and angular
conditions alone: target category and angle do not uniquely specify the spatial
distribution and energy of dominant scatterers. Existing angle-aware GANs
~\cite{ref6,ref7,ref8,ref9,ref10,ref11,ref12,ref13,ref14} and diffusion-based
SAR generators~\cite{ref25,ref26,ref27} improve controllability and training
stability, while DiT~\cite{ref28} strengthens global modeling. Nevertheless,
fixed harmonic angle encodings~\cite{ref32} and prompt-based conditioning do
not explicitly associate a requested view with measured target-specific
scattering evidence.

\begin{figure*}[!t]
  \centering
  \includegraphics[width=\textwidth]{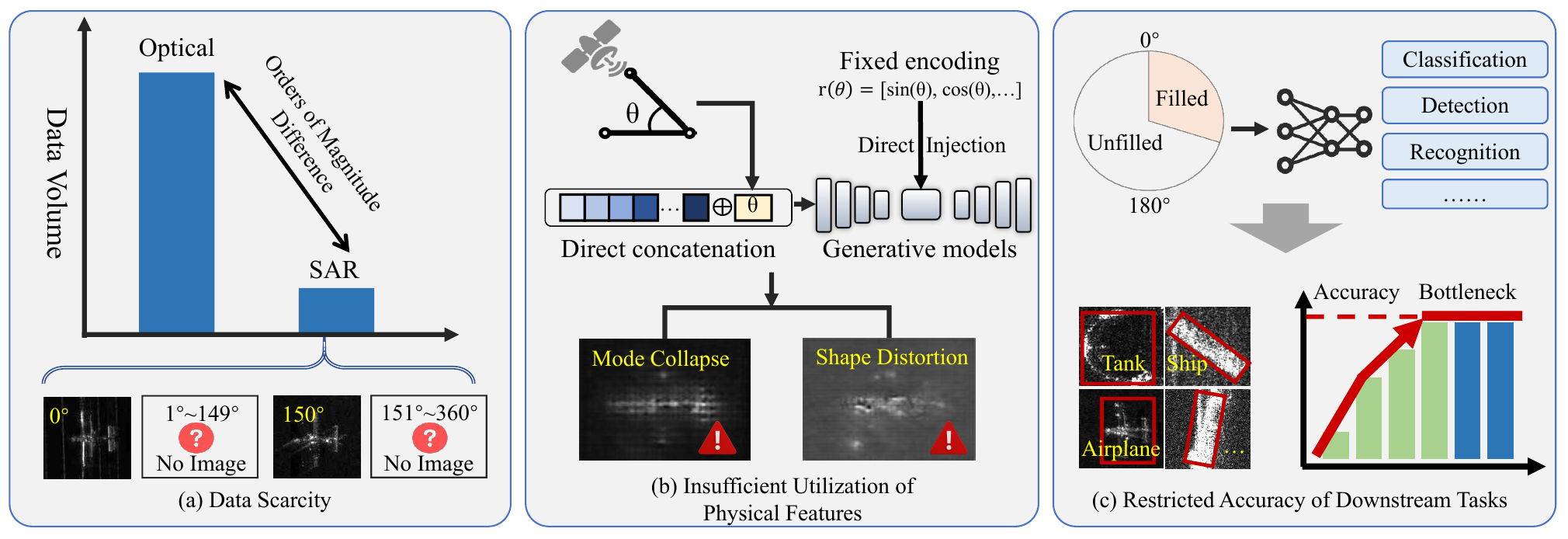}
  \caption{Key challenges in multi-aspect SAR image generation and interpretation.}
  \label{fig:fig2}
\end{figure*}

In addition, general-domain generative objectives do not explicitly constrain
local SAR scattering statistics, and the lack of structural evidence becomes
more pronounced when extrapolating beyond observed angles. Together with
incomplete measured angular coverage, these limitations lead to the three
challenges summarized in Fig.~\ref{fig:fig2}.

\begin{enumerate}[label=(\arabic*)]
\item Scarcity of high-quality, large-scale, densely sampled full-aspect datasets.
Public SAR datasets remain limited in sample size, target diversity,
scene/polarization coverage, and angular completeness~\cite{sarmae,Wang2024Few-shot},
restricting data-hungry learning and evaluation.

\item Insufficient exploitation of target scattering evidence.
Existing generators mainly treat category and angle as abstract conditions and
insufficiently exploit localized scattering cues in measured SAR images
~\cite{11174952,rs17223763,8864096}, leaving the relationship between
observation angle, scattering structure, and target appearance weakly constrained,
especially outside the measured angular range.

\item Limited gains on downstream tasks.
Insufficient coverage of scenarios, target types, and observation angles limits
downstream optimization and generalization~\cite{hungry,10382565,1};
existing generated data do not yet fully compensate for these deficiencies.
\end{enumerate}

To address these challenges, we construct FAIR-SAR-2M, a million-scale
measured-generated full-aspect SAR dataset, and propose SPhy-DiT.
SPhy-DiT couples image-free angle-conditioned synthesis with a
measured-evidence conditioning path within a shared MMDiT generator.
Admissible exemplars are restricted to the frozen generator-training pool,
enabling missing views to be synthesized using semantic conditions,
angle-dependent physical priors, and source-controlled measured scattering
evidence.

The main contributions of this work are as follows:
\begin{enumerate}[label=(\arabic*)]

\item We construct FAIR-SAR-2M, a large-scale measured-generated SAR dataset with dense full-aspect coverage.
FAIR-SAR-2M contains more than two million SAR target images from 23 unique
target categories across three resolution domains and covers all 360
integer-degree bins from $0^\circ$ to $359^\circ$. It provides explicit
measured/generated provenance, observation metadata, textual descriptions,
and target annotations for multi-aspect SAR generation and recognition.

\item We propose SPhy-DiT, a scattering-conditioned diffusion framework that jointly exploits semantic conditions and measured SAR evidence for multi-aspect synthesis.
AWAE provides scattering-informed continuous-angle modulation, PCM regularizes
local scattering statistics, and SDAEC forms the measured-evidence conditioning
path of the complete framework. SDAEC retrieves admissible measured exemplars
under dataset-specific source-separation rules and transforms them with the same
angle-conditioned SPhy-DiT generator. Across five evaluation domains,
SPhy-DiT reduces FID by 56.85\% on average relative to the second-best method
over interpolation and extrapolation settings.

\item We conduct extensive generation and downstream evaluations under dataset-specific leakage-control protocols.
Evaluations with 12 classifiers and six representative detectors demonstrate the
practical utility and robustness of FAIR-SAR-2M under few-shot,
measured-data-scarce, and limited-angle conditions. Generated-data augmentation
consistently improves all 72 classification configurations, with average absolute
gains of 0.24 in ACC and 0.43 in Kappa, while full-aspect augmentation improves
the six-detector mean mAP@50 by approximately 45.2\% relative to narrow-angle
measured-only training, further confirming the benefit of comprehensive angular
coverage for downstream ATR.
\end{enumerate}

\section{Related Work}

This section reviews representative measured SAR datasets and recent advances in GAN- and diffusion-based methods for SAR image generation and augmentation.
\subsection{Existing Open-Source Measured SAR Datasets}

Open-source measured SAR datasets remain limited in scale, target diversity,
or angular completeness. MSTAR~\cite{ref75} provides full-aspect vehicle
observations, although its effective sampling depends on the subset and
acquisition sequence, while ATRNet-STAR~\cite{ref76} substantially expands
category and sample scale. SAR-AIRcraft-1.0~\cite{ref73} covers multiple
aircraft types but lacks systematic angle annotations; OpenSARShip-2.0
~\cite{ref45} and SAR-Ship-Dataset~\cite{ref54} exhibit incomplete ship-angle
coverage; and MSAR-1.0~\cite{ref55} and SARDet-100K~\cite{ref56} provide
large-scale multi-category detection data without systematic degree-wise
angular annotations.

As summarized in Table~\ref{tab:sar_dataset}, few existing datasets simultaneously combine
large scale, broad target diversity, and dense coverage of all integer-degree aspect
bins. Generative completion therefore provides a practical and scalable means of
supplementing missing angular observations and improving overall angular completeness.

\subsection{GANs for SAR Image Generation}
GANs have been extensively explored to mitigate SAR data scarcity by generating samples under specified constraints. Early research primarily focused on single-attribute control, particularly category-conditioned generation. For instance, LDGAN~\cite{ref30} integrated class labels into the loss function alongside Wasserstein distance to enable multi-category SAR image synthesis. To enhance controllability, Du et al. concatenated noise, image features, and class labels as generator inputs~\cite{ref31}, while subsequent works combined conditional category information with gradient penalties to stabilize the adversarial training process~\cite{ref33}.

As the field matured, the focus shifted toward multi-dimensional and attribute-driven generation to better capture the geometric sensitivity of SAR. Shi et al. moved beyond simple classification by concatenating both angular and class information, enabling the generation of SAR images for arbitrary orientations and categories simultaneously~\cite{ref8}. Building on this multi-attribute approach, Song et al. employed attribute vectors that encode radar observation conditions and target features to perform data augmentation through latent attribute interpolation~\cite{ref9}.

Most recently, researchers have begun integrating physical principles into the GAN framework to improve the fidelity of electromagnetic scattering features. For example, a cyclic high-frequency information embedding method was proposed to specifically strengthen the learning of angular features in a manner consistent with SAR physics~\cite{ref32}. Despite these structural and physical refinements, GAN-based methods remain inherently susceptible to training instability and mode collapse. Furthermore, they often struggle to achieve the high precision required to represent complex amplitude and scattering characteristics compared to emerging likelihood-based generative paradigms.

\subsection{Diffusion Models for SAR Image Generation}

Diffusion models learn data distributions through iterative denoising, offering more stable training and reduced susceptibility to mode collapse compared with GANs. Combined with conditional inputs, they enable controllable generation and have recently been applied to remote sensing and SAR tasks. Liu et al. used low-resolution images as conditions to achieve super-resolution reconstruction of remote sensing images containing dense small targets~\cite{ref35}. Structural and content constraints were integrated for high-precision SAR-to-optical image translation~\cite{ref36}. Zhang et al. applied diffusion models to SAR ship target generation and reported improvements over conventional GAN-based approaches~\cite{ref24}. Chen et al. combined multiple attribute encodings with adaptive weighting of scattering centers to achieve controllable SAR image generation for ship targets~\cite{ref37}.

Although these studies have advanced conditional SAR image generation from multiple perspectives, several limitations persist. First, existing methods rarely model the amplitude and scattering characteristics inherent to SAR imaging. Second, most approaches focus on interpolation within the angle distribution observed in the training set to fill interval gaps, while continuous full-range generation receives limited attention, particularly for angles beyond the training boundaries. Third, although diffusion models can alleviate the training instability commonly associated with GANs, the lack of physics-aware conditioning mechanisms has limited their adoption for on-demand SAR image generation. As a result, their potential in this domain has not yet been fully explored. These limitations motivate the design of SPhy-DiT, which addresses physics-aware angular encoding and scattering-consistent generation within a unified diffusion transformer framework.

\section{The Proposed FAIR-SAR-2M}
\begin{figure*}[!t]
\centering
\includegraphics[width=\textwidth]{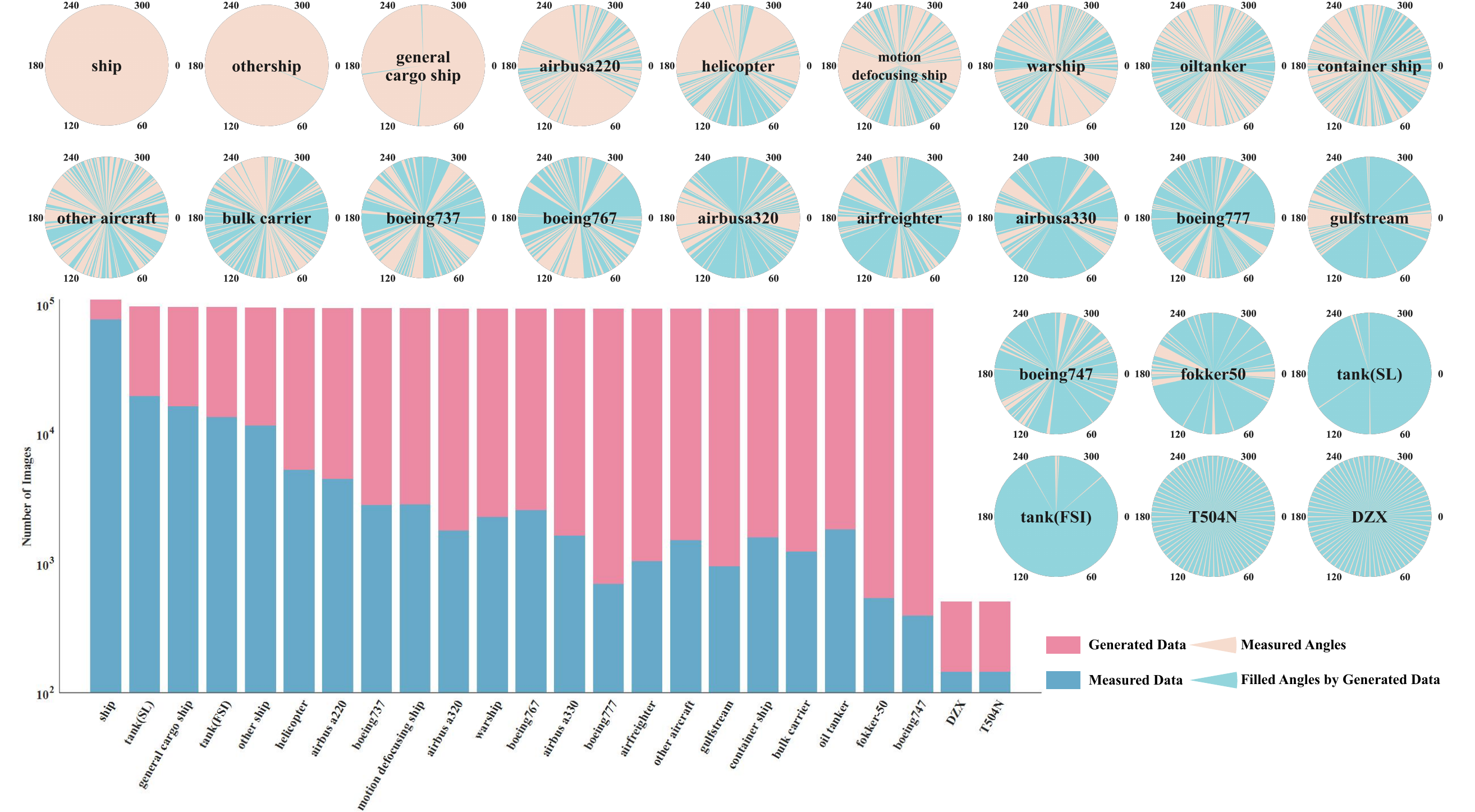}
\caption{Statistics and visualization of images and angles for each category (This figure illustrates the angular coverage and data volume of each category in FAIR-SAR-2M before and after the fusion of measured and generated data).}
\label{fig:visual_mega}
\end{figure*}

\begin{figure}[htbp]
\centering
\includegraphics[width=0.5\textwidth]{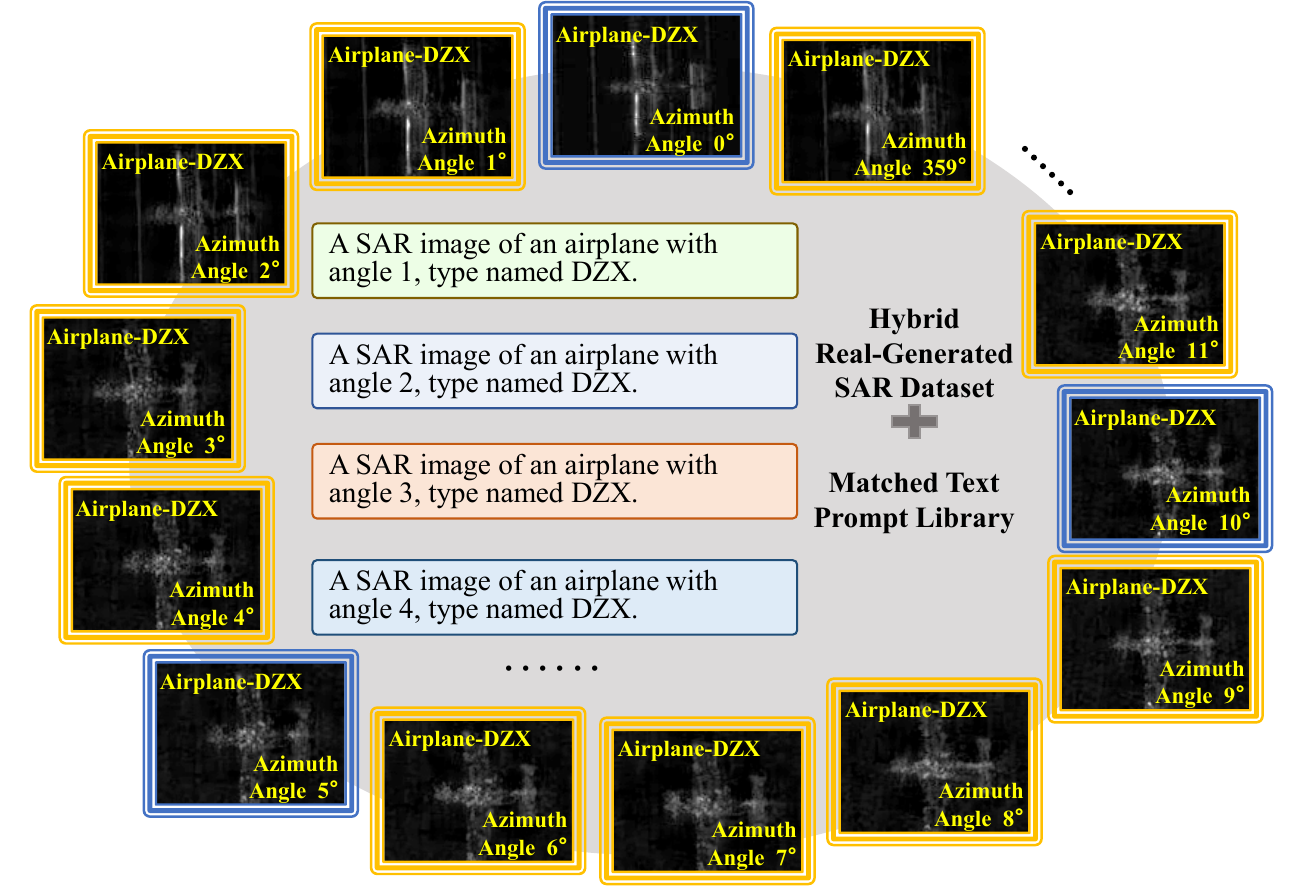}
\caption{Illustrative presentation of FAIR-SAR-2M. Taking DZX as an example, the
\textbf{blue-bordered} images represent measured data, and the
\textbf{brown-bordered} images represent supplementary generated angle data.}
\label{fig:visual_mega1}
\end{figure}

\subsubsection{Image Collection}
To address the limited angular coverage, scale, and diversity of existing SAR target datasets, we construct FAIR-SAR-2M by integrating original measured SAR observations with SPhy-DiT-generated samples. FAIR-SAR-HR uses only the original measured aircraft chips from SAR-Airplane~\cite{ref10} as its measured component, while its missing angular views are supplemented exclusively by SPhy-DiT-generated samples derived from these measured observations. FAIR-SAR-MR and FAIR-SAR-LR are constructed from the measured spotlight (SL) and fine stripmap (FSI) subsets of FAIR-CSAR~\cite{ref53}, respectively.

Only original measured observations from the source datasets are assigned the measured label in FAIR-SAR-2M. These measured images provide real scattering observations and physical observation metadata, including target category, imaging geometry, and polarization when available. SPhy-DiT is then used to synthesize complementary target views for angularly sparse categories. The generated images supplement rather than replace the measured observations. In the final release, measured and generated images are stored separately, and each image is indexed by an explicit JSONL manifest record. This design preserves measured/generated provenance while enabling all released categories to cover all 360 integer-degree bins from $0^\circ$ to $359^\circ$.

For FAIR-SAR-MR and FAIR-SAR-LR, we further enforce source-level isolation during generation and downstream evaluation. Generated augmentation samples are drawn from production objects disjoint from both generator-training sources and detector test scenes, preventing source leakage across generation and downstream ATR evaluation.

\subsubsection{Annotation}
We establish a standardized annotation system covering conditional metadata, textual descriptions, geometric annotations, and explicit data provenance. Each released image is associated with a structured JSONL record containing the relative image path, target category, measured/generated identity, and detailed observation-condition metadata. For FAIR-SAR-HR, the measured/generated identity is determined from the verified provenance of the original SAR-Airplane source samples: only authentic measured chips are labeled as measured, while all angular-completion samples generated by SPhy-DiT are explicitly labeled as generated.

For FAIR-SAR-HR, the angular variable is the azimuth angle. For FAIR-SAR-MR and FAIR-SAR-LR, the angular variable is the primary aspect angle. When available, the manifest also records polarization and incidence angle. A structured textual caption is deterministically constructed from these attributes, describing the target type and its observation condition. These captions serve as natural-language condition descriptions for text-conditioned SAR generation and can also support multi-modal SAR recognition tasks.

To support downstream ATR experiments, all three domains provide chip-level horizontal bounding boxes (HBBs) in the released 128$\times$128 image coordinate frame. The HBB is recorded in both \texttt{hbb\_xyxy} and \texttt{hbb\_xywh} formats. For FAIR-SAR-HR, DOTA-style oriented bounding box annotations are incorporated into the HR manifests and converted into chip-coordinate HBBs. For FAIR-SAR-MR and FAIR-SAR-LR, the manifests additionally retain source-scene information, including source image ID, source image path, crop box, and target polygon. These fields allow users to paste generated target chips back into corresponding SAR scenes and construct controlled downstream ATR detection experiments.

\subsection{Data Characteristics}

FAIR-SAR-2M consists of three domains: FAIR-SAR-HR, FAIR-SAR-MR, and FAIR-SAR-LR. FAIR-SAR-HR is constructed from the original measured subset of SAR-Airplane and covers two aircraft categories, DZX and T504N. Missing angular views are supplemented by SPhy-DiT-generated samples while preserving the original measured observations unchanged. FAIR-SAR-MR corresponds to the FAIR-CSAR SL subset and contains spotlight-mode SAR targets, including aircraft, tanks, and ships. It includes 20 fine-grained categories. FAIR-SAR-LR corresponds to the FAIR-CSAR FSI subset and contains fine-stripmap SAR targets from two categories: ships and tanks.

Each domain explicitly separates measured and generated SAR images. The measured subset contains only original observations from the corresponding source dataset, whereas the generated subset contains SPhy-DiT outputs used to supplement missing angular views. The released images are organized under measured and generated folders, and their corresponding JSONL manifests provide captions, category labels, angular labels, HBB annotations, and provenance fields. Compared with existing open-source SAR target datasets, FAIR-SAR-2M provides larger scale, denser degree-wise angular coverage, and richer metadata for SAR generation, classification, and ATR detection studies.

\subsubsection{Task Diversity}
As shown in Fig.~\ref{fig:visual_mega1}, FAIR-SAR-2M supports target classification, text-conditioned generation,
full-angle augmentation, and ATR classification and detection. All domains provide chip-level
HBB annotations, while FAIR-SAR-MR and FAIR-SAR-LR additionally retain
source-scene crop boxes and target polygons, enabling controlled paste-back
detection experiments on real scenes.

\subsubsection{Category and Scale Diversity}
FAIR-SAR-2M spans three resolution domains, diverse imaging modes,
target categories, polarizations, and scene contexts, ranging from
high-resolution SAR-Airplane chips to FAIR-CSAR spotlight and
fine-stripmap imagery. FAIR-SAR-MR and FAIR-SAR-LR further include
HH, HV, VH, and VV polarization data together with available incidence-
and attitude-angle metadata.

Across the three domains, the dataset contains 24 domain-specific class
groups corresponding to 23 unique target categories spanning aircraft,
tanks, and ships. In total, FAIR-SAR-2M contains more than 2.0 million
measured-generated target images, with the geographical distribution of
sampled scenes provided in the Appendix.

\subsection{Data Statistics and Visualization}
\begin{figure*}[!t]
\centering
\includegraphics[width=\textwidth]{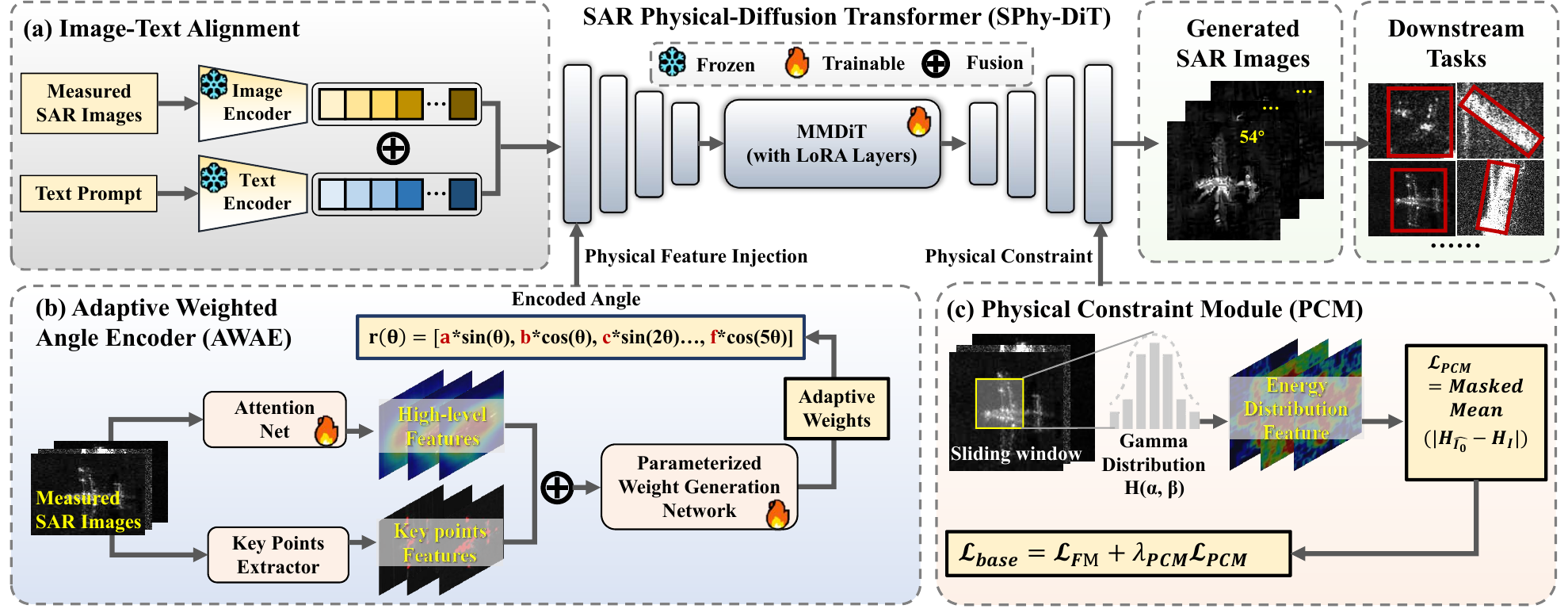}
\caption{Physics-aware base generator of SPhy-DiT. Structured observation metadata condition the MMDiT, AWAE injects scattering-aware angle features into the latent, and PCM regularizes an empirical local-entropy statistic of normalized grayscale amplitude proxies during training.}
\label{fig:architecture}
\end{figure*}
Detailed statistics for FAIR-SAR-2M are presented in Fig.~\ref{fig:visual_mega}.
The integration of generated data substantially expands the available volume.
Among the categories, ship images account for the largest share, followed by
tanks, while aircraft images are comparatively fewer. In terms of angular distribution, FAIR-SAR-2M addresses the inability of
measured data to cover all degree intervals, increasing the average angular
coverage from 45.6\% to 100\%. For the high-resolution FAIR-SAR-HR subset,
average angular coverage increases from 20\% to 100\%; for the FAIR-SAR-MR
subset, from 47.7\% to 100\%; and for the FAIR-SAR-LR subset, from 50.7\% to
100\%. After integration, all 23 unique target categories, including previously sparse targets such as DZX, T504N, and Fokker-50, cover all 360 integer-degree bins from $0^\circ$ to $359^\circ$, filling previously unrepresented integer-angle bins in the original measured data.

\section{The Proposed SPhy-DiT}

SPhy-DiT is designed around a simple premise: semantic and observation conditions specify the requested target view, while measured SAR observations provide complementary target-specific scattering evidence. The complete framework consists of an image-free synthesis path and a measured-evidence conditioning path that share the same angle-conditioned MMDiT generator. AWAE learns angle-dependent scattering modulation, while PCM regularizes local image-domain statistics during generator training. During generation, the image-free path first produces an initial target-angle base prediction, while SDAEC constructs the complementary measured-evidence path by retrieving admissible measured exemplars exclusively from the frozen generator-training pool and transforming them with the same SPhy-DiT generator under the requested observation condition. The two paths therefore provide complementary semantic-angle and measured-scattering cues within a unified generation framework. SDAEC forms the measured-evidence conditioning path of the complete SPhy-DiT framework.

\subsection{Semantic and Observation-Condition Encoding}

For each sample, a deterministic caption encodes the target category and available acquisition attributes, including attitude angle, incidence angle, polarization, and imaging subset. CLIP-L/14, OpenCLIP bigG/14, and T5-XXL map this caption to pooled and token-level embeddings, which condition the MMDiT through its multimodal attention blocks. The measured SAR image is encoded by the VAE into the training latent target. The text branch specifies what and under which observation geometry to generate. Scattering information enters through AWAE during training and through SDAEC during final generation.

\subsection{Adaptive Weighted Angle Encoder (AWAE)}

AWAE explicitly models the primary aspect angle (azimuth or attitude, depending on the dataset) $\theta$; other acquisition attributes remain in the structured caption and are also used by the reference selector when available. We first form a five-order circular harmonic basis:
\begin{equation}
\mathbf{h}(\theta)=
\bigoplus_{k=1}^{K}
\left[\sin(k\theta),\cos(k\theta)\right],
\end{equation}
Unlike a fixed sinusoidal encoding, AWAE adapts the contribution of each harmonic using scattering cues learned from measured SAR targets.

\subsubsection{Measured Scattering Representation}

Given a measured amplitude image $I$, a Harris-type response map $R_I$ identifies spatially stable high-response points. Here, \textit{scattering points} denotes image-domain proxies for salient scattering responses. After standardization, the salient scattering-point set is:
\begin{equation}
\mathcal{P}(I)=
\left\{(x,y)\,\middle|\,
\frac{R_I(x,y)-\mu_R}{\sigma_R+\varepsilon}>\tau
\right\}.
\end{equation}
From $\mathcal{P}(I)$, AWAE computes four interpretable statistics: point density, normalized spatial dispersion, mean standardized response, and response standard deviation. These statistics summarize how concentrated, spatially distributed, strong, and stable the salient responses are:
\begin{equation}
\mathbf{s}_{\mathrm{hand}}(I)=
\left[
\rho_{\mathcal{P}},
d_{\mathcal{P}},
\bar{R}_{\mathcal{P}},
\sigma_{R,\mathcal{P}}
\right].
\end{equation}
In parallel, two convolutional layers with sequential channel--spatial
attention extract a high-level amplitude descriptor
$\mathbf{s}_{\mathrm{deep}}(I)$ that captures complementary response
patterns. It is then concatenated with the handcrafted scattering
descriptor $\mathbf{s}_{\mathrm{hand}}(I)$ and projected to obtain
adaptive harmonic weights:
\begin{equation}
\boldsymbol{\omega}(I)=
\operatorname{Softmax}\!\left(
g_{\omega}\!\left[
\mathbf{s}_{\mathrm{deep}}(I);
\mathbf{s}_{\mathrm{hand}}(I)
\right]\right).
\end{equation}
The scattering-adaptive angle representation is then:
\begin{equation}
\boldsymbol{\psi}(\theta,I)
=\mathbf{h}(\theta)\odot\boldsymbol{\omega}(I).
\end{equation}
Thus, the adaptive harmonic weights are estimated from localized responses and amplitude features of measured targets, providing scattering-informed angular modulation.

\subsubsection{Measured-Image/No-Image Joint Training}
\begin{figure*}[!t]
\centering
\includegraphics[width=\textwidth]{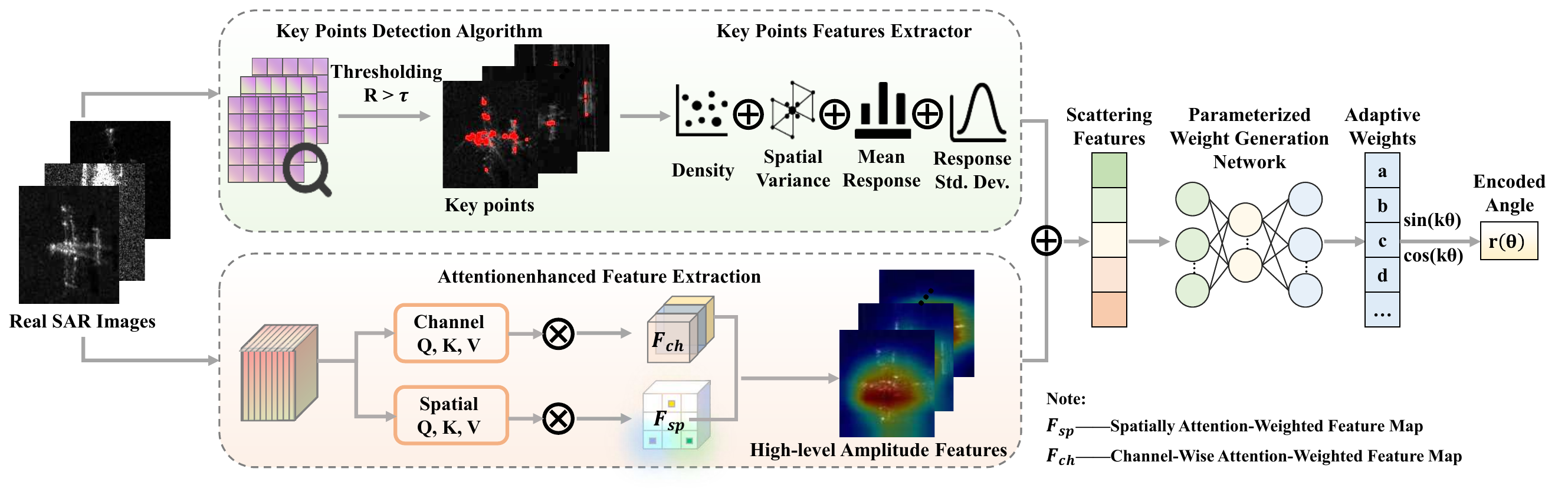}
\caption{The proposed Adaptive Weighted Angle Encoder (AWAE). During training, the measured-image branch derives adaptive harmonic weights from target scattering responses, while the complementary no-image branch learns deployable base weights for image-free inference.}
\label{fig:angle_encoder}
\end{figure*}
To support generation when a measured image at the requested view is unavailable, we train AWAE with two complementary stochastic branches. For approximately half of each training batch, the current measured target $I$ produces $\boldsymbol{\omega}(I)$. For the remaining samples, the image input is removed and AWAE uses a learned base-weight vector $\bar{\boldsymbol{\omega}}$:
\begin{equation}
\boldsymbol{\psi}_i=
\begin{cases}
\mathbf{h}(\theta_i)\odot\boldsymbol{\omega}(I_i), & b_i=1,\\
\mathbf{h}(\theta_i)\odot\bar{\boldsymbol{\omega}}, & b_i=0,
\end{cases}
\qquad b_i\sim\operatorname{Bernoulli}(0.5).
\end{equation}
Both branches share the same MMDiT and are optimized jointly. A learnable mapper $\mathcal{M}_{\theta}$ projects $\boldsymbol{\psi}_i$ to the latent channel dimension and injects it into the diffusion input:
\begin{equation}
\tilde{\mathbf{z}}_t=
\mathbf{z}_t+\mathcal{M}_{\theta}(\boldsymbol{\psi}_i).
\end{equation}
Formal base inference uses only the no-image branch, $\boldsymbol{\psi}(\theta,\varnothing)$, and therefore does not read a query or test image. The measured-image branch exposes the shared generator to target scattering patterns during training. SDAEC, described in Sec.~\ref{sec:sdaec}, supplies explicit source-disjoint measured scattering evidence during final generation.

\subsection{Physical Constraint Module (PCM)}

Although the diffusion objective encourages data-distribution learning, it does not explicitly constrain local image-domain statistics associated with SAR target responses. We therefore introduce the Physical Constraint Module (PCM), a training-time regularizer that compares an empirical local-statistical proxy between the predicted clean image $\hat{I}_0$ and its measured target $I$.

Following the Gamma-modeling literature for SAR intensity images~\cite{ref57}, PCM uses a local Gamma approximation of normalized grayscale amplitude proxies as a tractable image-domain statistical regularizer. It matches local Gamma entropy values rather than complete probability distributions; it therefore regularizes local statistical complexity and energy dispersion without claiming full scattering-distribution equivalence. In implementation, the image tensors are averaged across channels and linearly mapped from $[-1,1]$ using $(\cdot+1)/2$, with the measured-target proxy additionally clipped to $[0,1]$. Detailed pseudocode is provided in the Appendix.

For each sliding window $V_{xy}$ centered at $(x,y)$, let $\mu_{xy}$ and
$\varsigma_{xy}^{2}$ denote the local mean and variance. The Gamma shape and
scale parameters are estimated by the method of moments:
\begin{equation}
\begin{aligned}
\widetilde{\varsigma}_{xy}^{2}
&= \max\!\left(\varsigma_{xy}^{2},10^{-6}\right),
\\
\alpha_{xy}
&= \operatorname{clip}\!\left(
\frac{\mu_{xy}^{2}}{\widetilde{\varsigma}_{xy}^{2}},
0.1,100
\right), 
\\
\beta_{xy}
&= \operatorname{clip}\!\left(
\frac{\widetilde{\varsigma}_{xy}^{2}}
{\max(\mu_{xy},10^{-6})},
10^{-6},10^{6}
\right).
\end{aligned}
\end{equation}

The corresponding local Gamma entropy is:
\begin{equation}
H(x,y)=
\alpha_{xy}
+\ln\beta_{xy}
+\ln\Gamma(\alpha_{xy})
+(1-\alpha_{xy})\psi(\alpha_{xy}),
\end{equation}
where $\Gamma(\cdot)$ and $\psi(\cdot)$ denote the Gamma and digamma
functions, respectively. These bounds prevent unstable entropy values in
nearly uniform or low-energy windows. The resulting entropy map summarizes
local statistical complexity and energy dispersion, providing a
local-statistical constraint complementary to the diffusion objective.

Because SAR target chips often contain large low-energy background regions,
uniformly averaging the entropy discrepancy would allow background pixels to
dominate the physical constraint. PCM therefore constructs an energy mask from
the measured target:
\begin{equation}
M(x,y)=
\mathbb{I}\!\left[
|I(x,y)|^2>
\tau_{\mathrm{mask}}\max |I|^2
\right],
\end{equation}
where $\tau_{\mathrm{mask}}$ sets the scattering-energy threshold, focusing PCM on informative regions while suppressing weak background responses.

The PCM loss measures the absolute entropy discrepancy within the selected
regions:
\begin{equation}
\mathcal{L}_{\mathrm{PCM}}=
\frac{
\sum_{x,y}M(x,y)
\left|
H_{\hat{I}_0}(x,y)-H_I(x,y)
\right|
}{
\max\!\left(\sum_{x,y}M(x,y),1\right)
}.
\end{equation}
The valid-pixel count is lower-bounded by one during loss normalization
to avoid numerical instability when the selected region is empty or extremely
small, and the mask threshold is fixed at $\tau_{\rm mask}=10^{-4}$. The resulting PCM loss provides local statistical regularization while retaining flexibility for angle-dependent structural variation.

Finally, PCM is combined with the flow-matching objective:
\begin{equation}
\mathcal{L}_{\mathrm{base}}=
\mathcal{L}_{\mathrm{FM}}
+
\lambda_{\mathrm{PCM}}
\mathcal{L}_{\mathrm{PCM}},
\end{equation}
where $\lambda_{\mathrm{PCM}}$ balances distribution learning and local statistical regularization. Thus, $\mathcal{L}_{\mathrm{FM}}$ learns the conditional SAR distribution, while PCM regularizes local entropy statistics.

\subsection{Source-Disjoint Adaptive Exemplar Conditioning (SDAEC)}
\label{sec:sdaec}

SDAEC constitutes the measured-evidence conditioning path of the complete SPhy-DiT framework. The complementary image-free path first produces a target-angle base prediction \(B_q\) from Gaussian noise, the structured observation caption, and the angle-conditioned representation \(\psi(\theta_q,\emptyset)\). SDAEC then retrieves admissible measured exemplars from the frozen generator-training pool and processes them through the same angle-conditioned SPhy-DiT generator. The two paths therefore share the learned generator while differing only in whether explicit measured scattering evidence is supplied. Neither path accesses the query ground-truth image during validation or test generation.

For a query $q$, the legal reference pool is constructed only from the
generator-training partition:
\begin{equation}
\mathcal{R}(q)=
\left\{
r\in\mathcal{D}_{\mathrm{train}}
\ \middle|\
c_r=c_q,\ s_r\neq s_q
\right\},
\label{eq:sdaec_pool}
\end{equation}
where $c_q$ and $s_q$ denote the query category and source identity.
Polarization is additionally matched when available. Thus, no reference shares
the query source, and validation or test samples never enter the pool.

Admissible references are first ranked by available physical metadata,
including incidence/elevation-angle and circular attitude-angle differences.
A structural ranker trained exclusively on the training partition further evaluates low-frequency intensity, gradient correlation, and target shape consistency. At inference, all
structural-ranking features are computed pairwise between the image-free base
prediction \(B_q\) and each admissible measured reference \(I_{r_j}\), without
using any information from the query ground-truth image. Ground-truth images
are used only for training-partition queries to construct supervision labels
for the structural ranker, which is subsequently frozen before validation and
test inference. The resulting top-$K$ admissible references are denoted as:
\begin{equation}
\mathcal{I}_q^{(K)}
=
\left\{
I_{r_j}
\right\}_{j=1}^{K},
\qquad
r_j\in\mathcal{R}(q).
\label{eq:sdaec_ranked_references}
\end{equation}

Each exemplar is transformed toward the requested angle by the same
angle-conditioned SPhy-DiT generator:
\begin{equation}
\tilde{\mathbf{z}}_{r_j}
=
\operatorname{VAE}(I_{r_j})
+
\mathcal{M}_{\theta}
\left(
\boldsymbol{\psi}(\theta_q,\varnothing)
\right),
\end{equation}
\begin{equation}
C_{q,j}
=
\mathcal{G}_{\mathrm{SPhy}}
\left(
\tilde{\mathbf{z}}_{r_j},
\mathbf{p}_q,
\theta_q
\right),
\label{eq:sdaec_candidate}
\end{equation}
where $\mathbf{p}_q$ is the structured query caption. The image-to-image transformation strength is fixed at 0.05. The retrieved exemplar provides the measured initialization and target-specific scattering evidence, while the requested observation condition is specified by \(p_q\) and \(\psi(\theta_q,\emptyset)\). The resulting \(C_{q,j}\) is therefore a target-conditioned SPhy-DiT output.

For interpolation, SDAEC directly uses the highest-ranked reference-guided candidate as the final prediction:
\begin{equation}
\hat{I}_q=C_{q,1}.
\label{eq:sdaec_interpolation}
\end{equation}

For extrapolation, where reference compatibility is less certain, SDAEC
adaptively combines the image-free prediction and the active reference-guided
candidates. An aggregation operator estimates spatial weights and a bounded
residual from candidate evidence, observation metadata, and ranking features:
\begin{equation}
\left(
\boldsymbol{\pi}_q,\Delta_q
\right)
=
\mathcal{A}_{\boldsymbol{\eta}}
\left(
B_q,\,
\{C_{q,j},I_{r_j}\}_{j=1}^{K},\,
\mathbf{m}_q,\,
\mathbf{s}_q
\right),
\label{eq:sdaec_aggregation}
\end{equation}
where $\mathbf{m}_q$ and $\mathbf{s}_q$ denote observation metadata and ranking
information. The extrapolated image is:
\begin{equation}
\hat{I}_q=
\operatorname{clip}
\left(
\pi_{q,0}\odot B_q
+
\sum_{j=1}^{K}
\pi_{q,j}\odot C_{q,j}
+
\beta\Delta_q,\,
0,\,
1
\right),
\label{eq:sdaec_output}
\end{equation}
with $\sum_{j=0}^{K}\pi_{q,j}=1$ at each spatial location.

The active exemplar budget and aggregation parameters are selected only on the
validation partition:
\begin{equation}
\left(
K^{*},
\boldsymbol{\eta}^{*}
\right)
=
\underset{
K\in\mathcal{K},\,
\boldsymbol{\eta}\in\Omega_K
}{
\arg\max
}^{\mathrm{lex}}
\mathcal{Q}
\left(
\mathcal{D}_{\mathrm{val}};
K,\boldsymbol{\eta}
\right).
\label{eq:sdaec_selection}
\end{equation}
For each metric $l$, a direction-aware normalized margin relative to the
image-free prediction is defined as:
\begin{equation}
m_l =
d_l
\frac{
M_l-M_l^{\mathrm{base}}
}{
M_l^{\mathrm{base}}
},
\end{equation}
where $d_l=-1$ for FID and KID and $d_l=+1$ for PSNR, SSIM, and
MS-SSIM. The validation criterion is:
\begin{equation}
\mathcal{Q}
=
\left(
\min_l m_l,\,
\frac{1}{5}\sum_l m_l
\right),
\end{equation}
which is maximized lexicographically by first improving the worst normalized
margin and then the mean margin; remaining ties favor the smaller residual
strength $\beta$. The selected configuration is frozen before test evaluation.

Removing SDAEC disables the measured-exemplar conditioning path, leaving only
the image-free prediction:
\begin{equation}
\hat{I}_q^{\mathrm{w/o\ SDAEC}}=B_q.
\label{eq:without_sdaec}
\end{equation}

\section{Experimental Settings}
\label{exp}

We evaluate SPhy-DiT on four datasets covering diverse target types and imaging conditions. MSTAR~\cite{ref75} contains X-band spotlight SAR chips of ten ground vehicles; OpenSARShip-2.0~\cite{ref45} contains Sentinel-1 ship chips under varying sea conditions; SAR-Airplane~\cite{ref10} provides high-resolution aircraft targets, for which only the original measured subset is used as measured data in our experiments; and FAIR-CSAR~\cite{ref53} contains Gaofen-3 single-look complex imagery acquired in spotlight (SL) and fine stripmap (FSI) modes. For downstream evaluation, classification is conducted on all three FAIR-SAR-2M subsets, while aircraft detection is performed on FAIR-SAR-MR.

SPhy-DiT is trained with a learning rate of \(1\times10^{-4}\), an effective batch size of 16, and 10,000 optimization steps. AWAE uses five harmonics and equal sampling probabilities for the measured-image and no-image branches. For interpolation, fixed measured-data splits are used, with source-grouped splits when no official split is available. For extrapolation, training and test sets use non-overlapping angular ranges and remain fixed throughout training, model selection, and evaluation. SDAEC parameters are selected only on the validation partition and frozen for testing. Training is performed on a single NVIDIA A100 GPU.

For downstream tasks, all models use fixed data splits and consistent training hyperparameters within each experimental setting. In the classification experiments, few-shot refers specifically to the measured supervision budget of the downstream classifiers and does not constrain generator training. SPhy-DiT is trained independently on the predefined measured training partition for each generation scenario and is frozen before downstream classification sampling and evaluation. The downstream classifiers are then trained on their designated measured training samples, with generated samples additionally included in the augmented setting, and are evaluated exclusively on held-out measured samples. Classification uses a learning rate of \(1\times10^{-4}\), a batch size of 16, and 20 epochs. Detection uses official pretrained weights when available, a batch size of 16, and a fixed optimization budget of 10,000 steps. The reported results therefore reflect the practical end-to-end benefit of generated-data augmentation under the adopted training protocol.

Generation quality is evaluated using FID~\cite{ref46}, KID~\cite{ref47}, PSNR, SSIM~\cite{ref48}, and MS-SSIM~\cite{ref49}. Because SAR target chips are spatially small and some evaluation populations are limited, FID is computed using the 192-dimensional intermediate Inception representation, which improves covariance-estimation stability relative to the conventional 2048-dimensional feature space. The same feature dimension, preprocessing, and evaluation protocol are used for all datasets and methods.

For FAIR-CSAR, scene-level SAR observations are reconstructed from generated target chips using a fixed target-centered ROI protocol. Each generated \(128\times128\) chip is resized to its recorded crop box, inserted into the corresponding source scene without blending, and evaluated on a matched \(128\times128\) ROI centered on the annotated target. This target-centered evaluation is better aligned with the downstream task, and retains the target and local context while excluding distant unchanged background. Source scenes are used only for post-generation evaluation, and all methods share identical scenes, insertion geometry, and ROI coordinates. Classification is evaluated using ACC and Kappa. Detection is evaluated under a unified COCO-style HBB protocol at an IoU threshold of 0.5. For YOLO26n-OBB, the native oriented predictions are converted to their enclosing horizontal bounding boxes before COCO bbox evaluation. Therefore, all six detectors are compared using the same HBB AP@50 protocol.

\textbf{Data Partition Protocol}. The SPhy-DiT base generator is trained only on the measured training partition, and admissible references are drawn from the frozen generator-training pool. The SDAEC configuration is selected on the validation partition and frozen for testing. Synthetic test samples are generated only after training and model selection. For FAIR-CSAR, source identity denotes the original SAR scene, and all chips and polarizations derived from the same scene remain in the same partition. For chip-based benchmarks, source identity follows the strongest provenance identifier provided by the dataset; official splits are retained whenever available. When physical-target or original-scene identifiers are unavailable, we enforce strict partition-disjoint reference retrieval but do not interpret released-sample disjointness as physical-target independence. Accordingly, source-disjointness throughout this work is defined using dataset-specific source identities.

\section{Results}

This section presents the evaluation results on generation quality, ablation analysis, and downstream ATR tasks. It validates the effectiveness of SPhy-DiT and the practical value of FAIR-SAR-2M.
\subsection{Evaluation Results of Generation Quality}
\begin{figure}[!t]
\centering
\includegraphics[width=\linewidth]{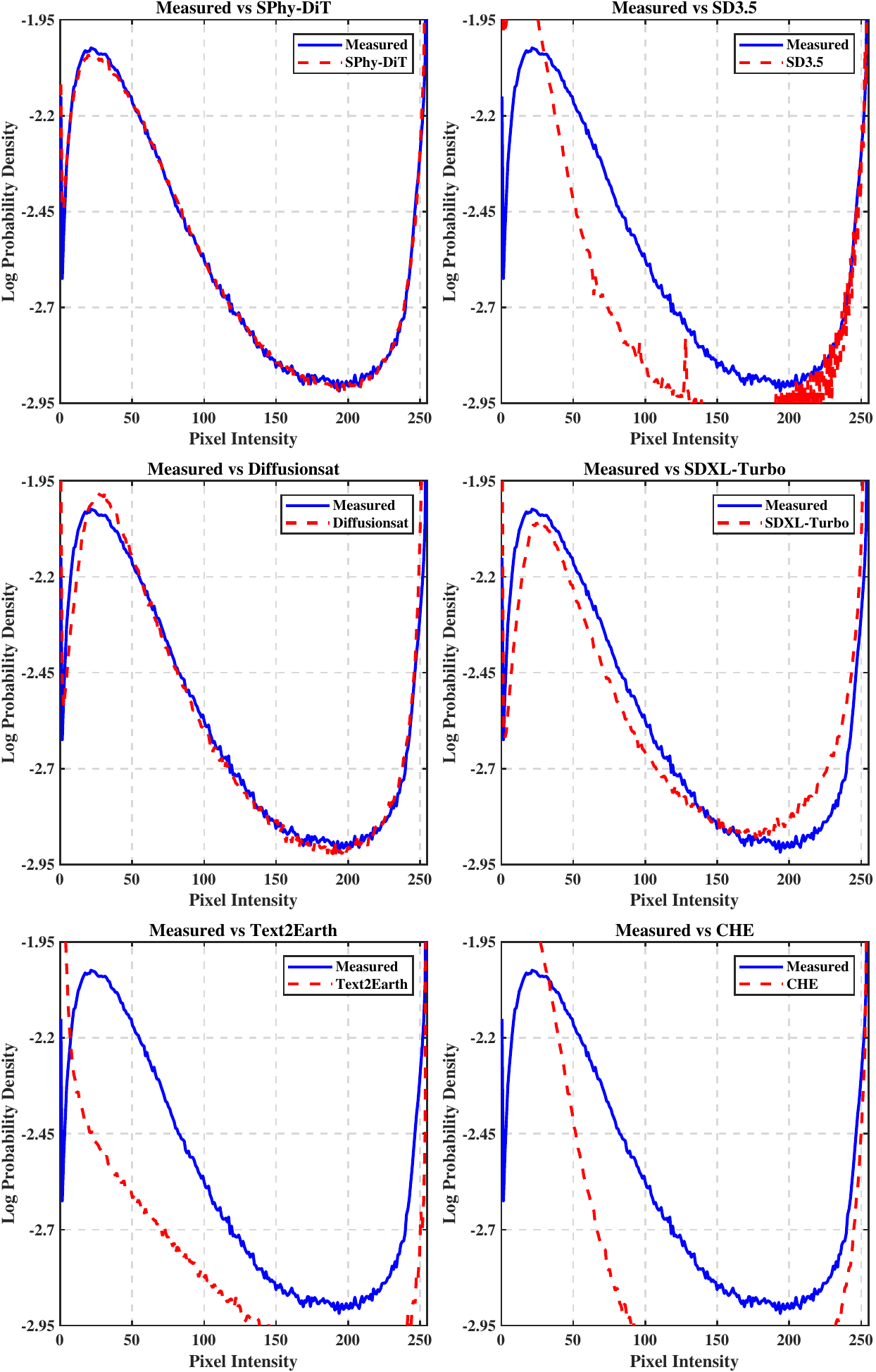}
\caption{Comparison of pixel intensity distributions between generated and measured SAR images. For each model, 100 generated images are randomly sampled and their pixel intensities are aggregated into a normalized histogram with 256 bins over the intensity range [0, 255]. The y-axis shows the base-10 logarithm of the probability density in each bin.}
\label{fig:log_intensive}
\end{figure}
\subsubsection{\textbf{Statistical Characteristics Analysis}}
The pixel intensity distribution of SAR images is jointly shaped by target scattering characteristics, imaging system parameters, and multiplicative speckle noise. Reproducing this distribution is therefore important for maintaining statistical consistency between generated and measured SAR imagery.
\begin{figure*}[!t]
\centering
\includegraphics[width=\textwidth]{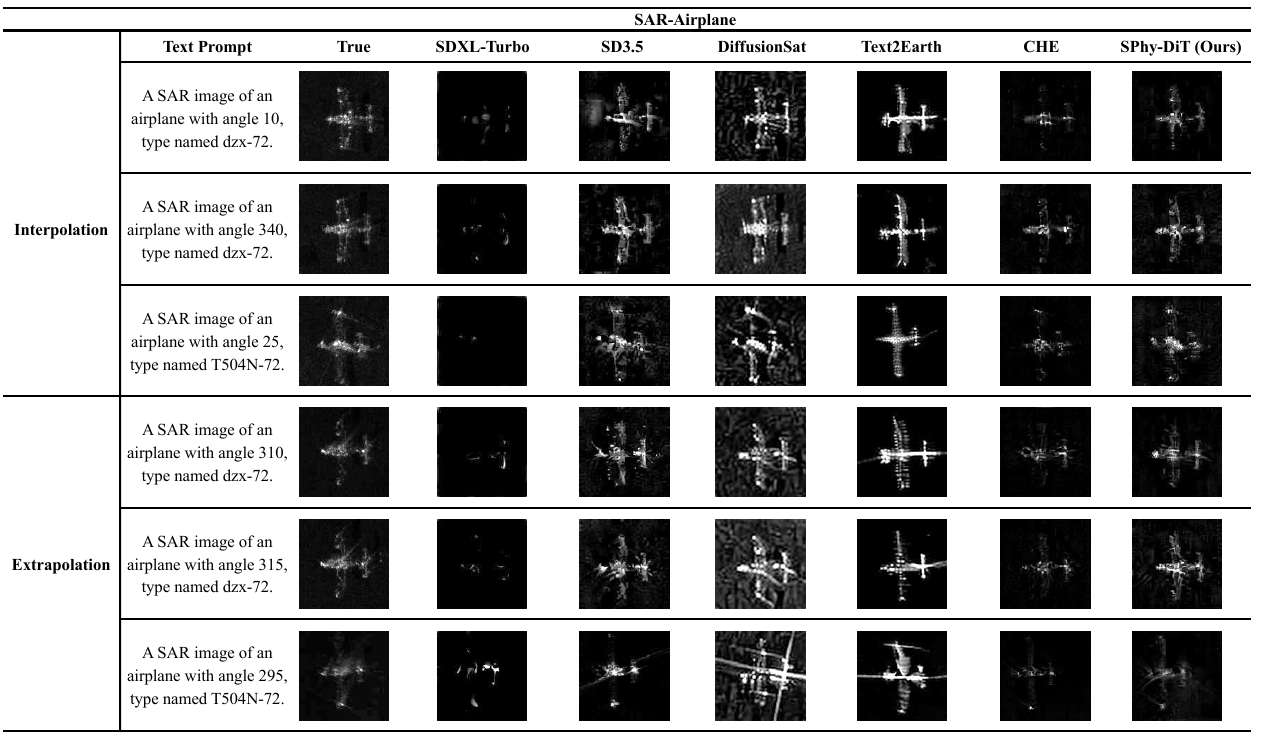}
\caption{Visual comparison of generated results from SPhy-DiT and baseline models, using the SAR-Airplane dataset as an example (interpolation and extrapolation results are both included).}
\label{fig:visual_airplane}
\end{figure*}
To assess the statistical fidelity of generated images, we compare the pixel intensity distributions produced by SPhy-DiT, SD3.5~\cite{ref29}, DiffusionSat~\cite{ref77}, SDXL-Turbo~\cite{ref52}, Text2Earth~\cite{ref78}, and Cyclic High-frequency information-based Embedding (CHE)~\cite{ref32} with those of measured SAR images. For each model, 100 generated images are randomly sampled, and their pixel intensities are aggregated into a normalized 256-bin histogram. The y-axis is reported as $\log_{10}$ probability density, which facilitates comparison of both dominant intensity regions and low-probability tails. The comparison is shown in Fig.~\ref{fig:log_intensive}.

Among the evaluated methods, SPhy-DiT shows the closest visual agreement with the measured distribution over both the dominant low-intensity region and the lower-probability tail. DiffusionSat follows the overall trend but exhibits larger local deviations, whereas the remaining methods show more pronounced shifts over parts of the dynamic range. These observations indicate that SPhy-DiT better reproduces the marginal intensity statistics of the measured SAR imagery.

\subsubsection{\textbf{Multi-Aspect Generation Quality Comparison}}
We evaluate the multi-aspect SAR image generation performance of SPhy-DiT against five representative baselines: the distilled diffusion model SDXL-Turbo~\cite{ref52}, the multimodal diffusion model SD3.5~\cite{ref29}, remote sensing generative models DiffusionSat~\cite{ref77} and Text2Earth~\cite{ref78}, and the SAR-specific angle encoder CHE~\cite{ref32}. All methods are evaluated using five metrics: FID, KID, PSNR, SSIM, and MS-SSIM. Results are presented in Table~\ref{tab:angle_combined}, with a visual comparison on SAR-Airplane shown in Fig.~\ref{fig:visual_airplane}. SPhy-DiT achieves the best overall performance in both interpolation and extrapolation, with clear advantages in distributional fidelity (FID and KID), pixel-level reconstruction quality (PSNR), and structural similarity (SSIM and MS-SSIM).

\begin{table*}[!t]
  \centering
  \caption{Generation quality evaluation for interpolation and extrapolation within and beyond the training angle range.}
  \label{tab:angle_combined}

  \renewcommand{\arraystretch}{1}
  \footnotesize
  \setlength{\tabcolsep}{4pt} % 缩小列间距，缓解 overfull

  \begin{tabular*}{\textwidth}{@{\extracolsep{\fill}} llcccccccccc@{}}
    \toprule
    \multirow{2}{*}{\textbf{Dataset}} & \multirow{2}{*}{\textbf{Method}}
    & \multicolumn{5}{c}{\textbf{Interpolation}}
    & \multicolumn{5}{c}{\textbf{Extrapolation}} \\
    \cmidrule{3-7} \cmidrule{8-12}
    & & FID$\downarrow$ & KID$\downarrow$ & PSNR$\uparrow$ & SSIM$\uparrow$ & MS-SSIM$\uparrow$
    & FID$\downarrow$ & KID$\downarrow$ & PSNR$\uparrow$ & SSIM$\uparrow$ & MS-SSIM$\uparrow$ \\
    \midrule
   % MSTAR

\multirow{6}{*}{MSTAR~\cite{ref75}}

& SDXL-Turbo & 89.5822 & 0.2606 & \underline{25.9800} & 0.3144 & 0.6099 & 77.2597 & 0.2238 & \underline{26.9710} & 0.3487 & 0.6030 \\

& SD3.5 & 10.6969 & 0.0610 & 25.3213 & 0.4754 & 0.7052 & \underline{8.8192} & \textbf{0.0375} & 26.1842 & 0.4604 & \underline{0.7230} \\

& DiffusionSat & 29.0018 & 0.0926 & 18.5797 & 0.3692 & 0.6054 & 24.8210 & 0.1306 & 17.8633 & 0.3583 & 0.5249 \\

& Text2Earth & 37.3797 & 0.0802 & 25.4310 & 0.3687 & \underline{0.7395} & 56.1917 & 0.1365 & 23.9107 & 0.3163 & 0.7042 \\

& CHE & \underline{9.1761} & \underline{0.0543} & 25.0767 & \underline{0.4760} & 0.6882 & 10.5074 & 0.0462 & 25.1303 & \underline{0.4735} & 0.6835 \\

& \textbf{SPhy-DiT (Ours)}
& \textbf{1.6319} & \textbf{0.0344} & \textbf{29.7153}
& \textbf{0.6855} & \textbf{0.8298}
& \textbf{3.4954} & \underline{0.0433} & \textbf{27.8555}
& \textbf{0.6360} & \textbf{0.7830} \\

\midrule

   % OpenSAR-Ship

    \multirow{6}{*}{\makecell[l]{OpenSAR-\\Ship 2.0~\cite{ref45}}} 

    & SDXL-Turbo & 74.1555 & 0.0918 & 21.4875 & 0.1779 & 0.5228 & 86.5561 & 0.1192 & \textbf{24.4720} & 0.2221 & 0.5561 \\ 

    & SD3.5 & 7.6384 & 0.0274 & 21.0579 & 0.3688 & 0.5481 & \underline{8.5153} & \underline{0.0721} & 22.6216 & \underline{0.4173} & \underline{0.6500} \\ 

    & DiffusionSat & 25.6814 & 0.0353 & 16.2662 & 0.3135 & 0.5634 & 15.9702 & 0.0781 & 21.6434 & 0.3867 & 0.6227 \\ 

    & Text2Earth & 12.9871 & 0.1266 & \underline{21.8317} & 0.2325 & 0.6325 & 37.2509 & 0.1122 & 10.7621 & 0.2103 & 0.2917 \\ 

    & CHE & \underline{7.0813} & \underline{0.0270} & 20.5008 & \underline{0.4362} & \underline{0.6589} & 12.4573 & 0.1627 & 22.8918 & 0.3742 & 0.6248\\

    & \textbf{SPhy-DiT (Ours)}
& \textbf{2.2338} & \textbf{0.0212} & \textbf{24.2760}
& \textbf{0.5672} & \textbf{0.7049}
& \textbf{4.7710} & \textbf{0.0534}
& \underline{24.3070}
& \textbf{0.5936}
& \textbf{0.6886} \\

    \midrule

   % SAR-Airplane

    \multirow{6}{*}{SAR-Airplane~\cite{ref10}} 

    & SDXL-Turbo & 29.5828 & 0.1790 & 21.1408 & 0.2796 & 0.6098 & 12.7077 & 0.1875 & \underline{23.6848} & 0.3639 & 0.5834 \\ 

    & SD3.5 & \underline{4.5000} & 0.1623 & 21.5250 & 0.4655 & 0.6286 & 15.3504 & 0.1836 & 21.7579 & 0.5417 & 0.5481 \\ 

    & DiffusionSat & 27.5115 & \underline{0.1545} & 18.5621 & 0.4160 & 0.5037 & 84.2642 & 0.2321 & 17.2556 & 0.2618 & 0.3099 \\ 

    & Text2Earth & 7.1390 & 0.1868 & 17.8526 & 0.3008 & 0.5310 & 6.0758 & 0.2247 & 17.2908 & 0.3818 & 0.5046 \\ 

    & CHE & 4.7115 & 0.1596 & \underline{22.3760} & \underline{0.5135} & \underline{0.6872} & \underline{5.6322} & \underline{0.1814} & 23.4761 & \underline{0.5425} & \underline{0.6340} \\

   & \textbf{SPhy-DiT (Ours)}
& \textbf{1.0965} & \textbf{0.0616}
&  \textbf{26.5396} & \textbf{0.6391}
&  \textbf{0.8143}
& \textbf{1.8294} & \textbf{0.0834}
& \textbf{25.7521}
& \textbf{0.6475}
& \textbf{0.7060} \\

    \midrule

    % FAIR‑CSAR (SL)

    \multirow{6}{*}{\makecell[l]{FAIR-CSAR (SL)~\cite{ref53}}} 

    & SDXL-Turbo & \underline{7.1266} & 0.0451 & \underline{16.0059} & 0.6919 & \underline{0.6156} & \underline{15.6227} & 0.0495 & \underline{15.0221} & 0.6344 & 0.5549 \\ 

    & SD3.5 & 11.9306 & \underline{0.0371} & 14.9940 & 0.6843 & 0.5672 & 29.9188 & 0.0454 & 14.6425 & \underline{0.6365} & 0.5579 \\ 

    & DiffusionSat & 12.2562 & 0.0421 & 15.9230 & \underline{0.6929} & 0.6001 & 25.3093 & \underline{0.0388} & 14.8729 & 0.6315 & 0.5377 \\ 

    & Text2Earth & 17.1446 & 0.0714 & 14.2334 & 0.6769 & 0.5352 & 28.6194 & 0.0663 & 13.5270 & 0.6240 & 0.5034 \\ 

    & CHE & 7.9615 & 0.0390 & 15.3961 & 0.6866 & 0.5786 & 37.5510 & 0.0437 & 14.5411 & 0.6301 & \underline{0.5585} \\

    & \textbf{SPhy-DiT (Ours)} & \textbf{4.2203} & \textbf{0.0066} & \textbf{20.1129} & \textbf{0.7705} & \textbf{0.7605} & \textbf{7.2378} & \textbf{0.0375} & \textbf{16.2250} & \textbf{0.6365} & \textbf{0.5681} \\

    \midrule

    % FAIR‑CSAR (FSI)

    \multirow{6}{*}{\makecell[l]{FAIR-CSAR (FSI)~\cite{ref53}}} 

    & SDXL-Turbo & 0.6371 & \underline{0.0120} & 21.2515 & 0.9050 & 0.8601 & \underline{1.5709} & 0.0630 & \underline{17.7186} & 0.8158 & \underline{0.7074} \\ 

    & SD3.5 & 1.1780 & 0.0269 & 20.5663 & 0.9024 & 0.8417 & 1.7159 & 0.0998 & 17.2973 & \underline{0.8165} & 0.7048 \\ 

    & DiffusionSat & 0.6552 & 0.0146 & \underline{21.6521} & \underline{0.9057} & \underline{0.8626} & 2.3789 & 0.0735 & 17.3501 & 0.8129 & 0.6699 \\ 

    & Text2Earth & 0.8293 & 0.0206 & 20.3907 & 0.8979 & 0.8280 & 3.1392 & \underline{0.0588} & 16.9509 & 0.8078 & 0.6852 \\ 

    & CHE & \underline{0.3705} & 0.0298 & 21.0338 & 0.9048 & 0.8531 & 2.0785 & 0.0835 & 16.5698 & 0.8108 & 0.6853 \\

    & \textbf{SPhy-DiT (Ours)} & \textbf{0.1137} & \textbf{0.0014} & \textbf{27.5442} & \textbf{0.9484} & \textbf{0.9382} & \textbf{1.4676} & \textbf{0.0569} & \textbf{18.2499} & \textbf{0.8187} & \textbf{0.7157} \\

    \bottomrule

  \end{tabular*}

  \medskip

  \parbox{\linewidth}{The best results for each column are highlighted in \textbf{bold}, and the second-best are \underline{underlined}.}

\end{table*}

On MSTAR and OpenSAR-Ship 2.0, SPhy-DiT performs particularly well in interpolation, achieving the strongest overall results across distributional and structural metrics. Its advantage is largely retained in extrapolation, especially in FID, SSIM, and MS-SSIM. Although KID is not consistently the best under unseen angles, the overall results indicate that SPhy-DiT preserves distributional fidelity and structural consistency more reliably than the competing methods. In comparison, CHE and SD3.5 remain competitive on individual metrics but show less consistent performance across interpolation and extrapolation.

The advantage of SPhy-DiT is more pronounced on the SAR-Airplane dataset. Compared with the second-best method, its FID is reduced by 75.63\% in interpolation and 67.52\% in extrapolation. It also achieves the best overall performance across the remaining evaluation metrics, indicating stronger robustness to large angle variations and unseen observation angles. The visual results in Fig.~\ref{fig:visual_airplane} further support this observation.

Similar trends are observed on FAIR-CSAR. Under the SL mode, SPhy-DiT reduces FID by 40.78\% in interpolation and 53.67\% in extrapolation relative to the second-best method. Under the FSI mode, the reduction reaches 69.31\% in interpolation. These gains are accompanied by consistently strong structural similarity, showing that the advantage of SPhy-DiT is maintained across different SAR acquisition modes rather than being limited to a specific dataset.

Overall, SPhy-DiT provides the most consistent generation quality across the evaluated datasets and diverse imaging conditions. Its main advantage lies in jointly preserving distributional fidelity and structural information, rather than improving only a single evaluation metric. The results further show that this advantage generally extends beyond the training angle range, supporting the effectiveness and generalization capability of SPhy-DiT for multi-aspect SAR image generation.

\subsection{Ablation Studies}

\subsubsection{\textbf{Ablation of SPhy-DiT Modules}}

To examine the contribution of each component, we compare the complete SPhy-DiT with a baseline without the proposed modules and three variants that individually remove AWAE, PCM, or SDAEC. Results are reported in Table~\ref{tab:ablation_combined}.

\begin{table*}[!t]
  \centering
  \caption{Component ablation results of SPhy-DiT under interpolation and extrapolation settings. Removing SDAEC disables the complete measured-exemplar conditioning path.}
  \label{tab:ablation_combined}

  \renewcommand{\arraystretch}{1}
  \footnotesize
  \setlength{\tabcolsep}{4pt}

  \begin{tabular*}{\textwidth}{@{\extracolsep{\fill}} llcccccccccc@{}}
    \toprule
    \multirow{2}{*}{\textbf{Dataset}}
    & \multirow{2}{*}{\textbf{Method}}
    & \multicolumn{5}{c}{\textbf{Interpolation}}
    & \multicolumn{5}{c}{\textbf{Extrapolation}} \\
    \cmidrule{3-7}\cmidrule{8-12}
    & & FID$\downarrow$ & KID$\downarrow$
      & PSNR$\uparrow$ & SSIM$\uparrow$ & MS-SSIM$\uparrow$
    & FID$\downarrow$ & KID$\downarrow$
      & PSNR$\uparrow$ & SSIM$\uparrow$ & MS-SSIM$\uparrow$ \\
    \midrule

    % MSTAR
    \multirow{5}{*}{MSTAR~\cite{ref75}}
    & w/o All Modules
    & 10.6969 & 0.0610 & 25.3213 & 0.4754 & 0.7052
    & 8.8192 & \textbf{0.0375} & 26.1842 & 0.4604 & 0.7230 \\

    & w/o AWAE
    & \underline{1.7533} & \underline{0.0430}
    & \underline{29.5947} & \underline{0.6814} & \underline{0.8204}
    & 4.0183 & 0.0471 & 27.1066 & 0.6290 & \underline{0.7809} \\

    & w/o PCM
    & 5.9508 & 0.0517 & 29.1465 & 0.5205 & 0.8178
    & 11.9866 & 0.0651 & \underline{27.3911} & 0.4519 & 0.7769 \\

    & w/o SDAEC
    & 10.1936 & 0.0607 & 23.8384 & 0.4907 & 0.6578
    & \underline{3.9283} & 0.0486 & 27.2003
    & \underline{0.6305} & 0.7761 \\

    & \textbf{SPhy-DiT (Ours)}
    & \textbf{1.6319} & \textbf{0.0344}
    & \textbf{29.7153} & \textbf{0.6855} & \textbf{0.8298}
    & \textbf{3.4954} & \underline{0.0433}
    & \textbf{27.8555} & \textbf{0.6360} & \textbf{0.7830} \\

    \midrule

    % OpenSAR-Ship 2.0
    \multirow{5}{*}{\makecell[l]{OpenSAR-\\Ship 2.0~\cite{ref45}}}
    & w/o All Modules
    & 7.6384 & 0.0274 & 21.0579 & 0.3688 & 0.5481
    & 8.5153 & 0.0721 & 22.6216 & 0.4173 & 0.6500 \\

    & w/o AWAE
    & \underline{2.2412} & 0.0254
    & \underline{24.2593} & \underline{0.5580} & 0.7001
    & 5.2107 & 0.0621 & 24.0432 & 0.5732 & 0.6861 \\

    & w/o PCM
    & 3.4049 & \underline{0.0252}
    & 23.9929 & 0.4865 & \underline{0.7024}
    & 11.7568 & 0.0702 & 24.0460 & 0.4150 & 0.6835 \\

    & w/o SDAEC
    & 30.0909 & 0.0308 & 21.2312 & 0.4399 & 0.5714
    & \underline{5.0037} & \underline{0.0598}
    & \underline{24.1098} & \underline{0.5815} & \underline{0.6882} \\

    & \textbf{SPhy-DiT (Ours)}
    & \textbf{2.2338} & \textbf{0.0212}
    & \textbf{24.2760} & \textbf{0.5672} & \textbf{0.7049}
    & \textbf{4.7710} & \textbf{0.0534}
    & \textbf{24.3070} & \textbf{0.5936} & \textbf{0.6886} \\

    \midrule

    % SAR-Airplane
    \multirow{5}{*}{SAR-Airplane~\cite{ref10}}
    & w/o All Modules
    & 4.5000 & 0.1623 & 21.5250 & 0.4655 & 0.6286
    & 15.3504 & 0.1836 & 21.7579 & 0.5417 & 0.5481 \\

    & w/o AWAE
    & \underline{1.5606} & \underline{0.0809}
    & \underline{26.0731} & 0.6002 & 0.7935
    & \underline{1.9590} & 0.1039
    & 25.3381 & 0.5389 & 0.6811 \\

    & w/o PCM
    & 1.8410 & 0.1049 & 26.0346 & 0.5536 & \underline{0.8076}
    & 2.2944 & 0.0942 & 25.1702 & 0.5637 & 0.6924 \\

    & w/o SDAEC
    & 1.8858 & 0.1370 & 23.6927 & \underline{0.6113} & 0.7306
    & 1.9631 & \underline{0.0914}
    & \underline{25.5067} & \underline{0.6311} & \underline{0.6927} \\

    & \textbf{SPhy-DiT (Ours)}
    & \textbf{1.0965} & \textbf{0.0616}
    & \textbf{26.5396} & \textbf{0.6391} & \textbf{0.8143}
    & \textbf{1.8294} & \textbf{0.0834}
    & \textbf{25.7521} & \textbf{0.6475} & \textbf{0.7060} \\

    \midrule

    % FAIR-CSAR (SL)
    \multirow{5}{*}{\makecell[l]{FAIR-CSAR (SL)\\\cite{ref53}}}
    & w/o All Modules
    & 11.9306 & 0.0371 & 14.9940 & 0.6843 & 0.5672
    & 29.9188 & 0.0454 & 14.6425 & \underline{0.6365} & 0.5579 \\

    & w/o AWAE
    & 4.2758 & 0.0067 & 19.9455
    & \underline{0.7639} & \underline{0.7605}
    & \underline{7.6292} & \underline{0.0441}
    & \underline{16.0744} & 0.6353 & \underline{0.5660} \\

    & w/o PCM
    & \underline{4.2572} & \underline{0.0066}
    & \underline{20.0552} & 0.7517 & 0.7573
    & 7.7527 & 0.0529 & 16.0018 & 0.6363 & 0.5501 \\

    & w/o SDAEC
    & 4.4192 & 0.0300 & 15.6809 & 0.6857 & 0.5798
    & 7.8007 & 0.0661 & 14.7288 & 0.6347 & 0.5390 \\

    & \textbf{SPhy-DiT (Ours)}
    & \textbf{4.2203} & \textbf{0.0066}
    & \textbf{20.1129} & \textbf{0.7705} & \textbf{0.7605}
    & \textbf{7.2378} & \textbf{0.0375}
    & \textbf{16.2250} & \textbf{0.6365} & \textbf{0.5681} \\

    \midrule

    % FAIR-CSAR (FSI)
    \multirow{5}{*}{\makecell[l]{FAIR-CSAR (FSI)\\\cite{ref53}}}
    & w/o All Modules
    & 1.1780 & 0.0269 & 20.5663 & 0.9024 & 0.8417
    & 1.7159 & 0.0998 & 17.2973 & \underline{0.8165}
    & \underline{0.7048} \\

    & w/o AWAE
    & 0.1230 & \underline{0.0025}
    & 27.2044 & 0.9476 & 0.9060
    & 1.5129 & \underline{0.0651}
    & 18.0013 & 0.8116 & 0.7034 \\

    & w/o PCM
    & \underline{0.1185} & 0.0026
    & \underline{27.4890} & \underline{0.9480} & \underline{0.9250}
    & \underline{1.4997} & 0.0751
    & \underline{18.1304} & 0.8103 & 0.6990 \\

    & w/o SDAEC
    & 0.5418 & 0.0233 & 20.3865 & 0.9010 & 0.8384
    & 1.6400 & 0.0976 & 16.9876 & 0.8145 & 0.6859 \\

    & \textbf{SPhy-DiT (Ours)}
    & \textbf{0.1137} & \textbf{0.0014}
    & \textbf{27.5442} & \textbf{0.9484} & \textbf{0.9382}
    & \textbf{1.4676} & \textbf{0.0569}
    & \textbf{18.2499} & \textbf{0.8187} & \textbf{0.7157} \\

    \bottomrule

  \end{tabular*}

  \medskip

  \parbox{\linewidth}{
  The best and second-best results in each metric column are highlighted in
  \textbf{bold} and \underline{underlined}, respectively.
  }

\end{table*}

The ablation results in Table~\ref{tab:ablation_combined} confirm that AWAE,
PCM, and SDAEC provide complementary benefits. Removing either AWAE or PCM
consistently degrades the overall generation quality. Compared with the better
of these two ablated variants in each setting, the complete model further
reduces FID by approximately 7.7\% on average. This result shows that angular
scattering representation and local statistical regularization cannot fully
replace each other. AWAE improves the modeling of angle-dependent scattering variation, while PCM constrains local entropy discrepancies during training. Their joint use produces more accurate and structurally stable
predictions than either component alone.

The SDAEC ablation evaluates the measured-evidence conditioning path of the complete SPhy-DiT framework. Removing SDAEC retains the image-free SPhy-DiT prediction but disables explicit measured-exemplar conditioning, so the comparison directly quantifies the contribution of measured scattering evidence within the proposed framework. The full model outperforms this variant in every reported
metric across all datasets and both protocols. Averaged across datasets, SDAEC reduces FID by approximately 60.4\% for interpolation and 8.0\% for
extrapolation. The larger interpolation gain reflects the availability of
closely matched measured exemplars within the observed angular range. Under
extrapolation, SDAEC remains beneficial by adjusting the active exemplar set
and aggregation policy using the validation partition.

Overall, the three proposed components address distinct but complementary limitations of multi-aspect SAR generation. AWAE explicitly models continuous angular variation, PCM regularizes local image-domain statistical structure, and SDAEC introduces source-disjoint measured structural evidence during generation. Their complementary roles jointly improve both angular controllability and structural fidelity, explaining why the complete SPhy-DiT achieves the strongest and most consistent overall performance across different datasets, imaging modes, and angular protocols.

\subsubsection{\textbf{The Effects of Different Sliding Windows}}
\begin{figure}
\centering
\includegraphics[width=0.5\textwidth]{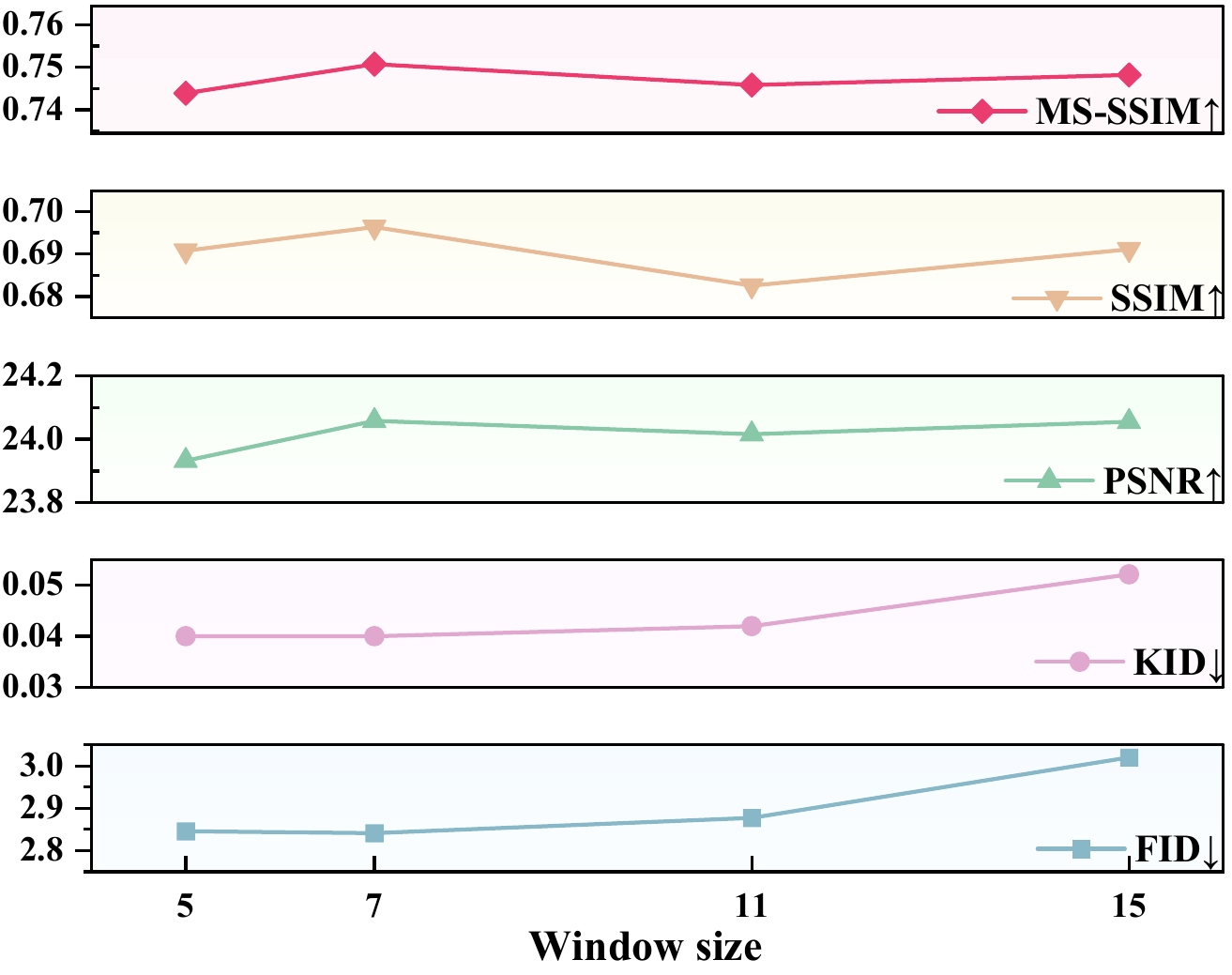}
\caption{Effect of sliding window size in PCM on generation quality metrics, averaged over interpolation and extrapolation scenarios across all datasets.}
\label{fig:widowsize}
\end{figure}

We conducted comparative experiments on the sliding window size used in PCM for calculating amplitude entropy. Results are shown in Fig.~\ref{fig:widowsize}, where all metrics are averaged over both interpolation and extrapolation scenarios across datasets.

A $7\times7$ neighborhood provides the best overall trade-off. Compared with $5\times5$, a $7\times7$ window improves PSNR, SSIM, and MS-SSIM while maintaining comparable distributional fidelity. Relative to $15\times15$, it reduces FID and KID by approximately 7.1\% and 23.4\%, respectively, with marginal improvements in structural metrics. Considering the overall performance across all five metrics, we adopt a $7\times7$ window in the remaining experiments.

\subsection{Evaluation Results of Downstream Tasks}

To evaluate the practical utility of FAIR-SAR-2M, we conduct classification experiments across all three subsets and aircraft detection experiments on FAIR-SAR-MR. Aircraft targets are selected because they are relatively scarce and exhibit high inter-class similarity, making them a challenging setting for fine-grained detection.

\subsubsection{Classification Results}

To evaluate the utility of generated-data augmentation under limited measured supervision, we construct a few-shot downstream classification setting in which only a small number of measured samples per class are available for classifier training.

For FAIR-SAR-MR and FAIR-SAR-LR, 5 measured samples per class are used for classifier training and 20 disjoint measured samples are reserved for testing. In the augmented setting, 50 generated samples per class are added to the same 5 measured training samples. For FAIR-SAR-HR, whose available generated pool is smaller, 5 measured samples per class are used for classifier training, 10 disjoint measured samples are reserved for testing, and 15 generated samples per class are added in the augmented setting. For each subset, the measured-only and augmented settings use identical measured training and test splits and differ only in the inclusion of generated training samples. We evaluate twelve representative classifier architectures, including AconvNet~\cite{ref58}, DenseNet~\cite{ref59}, VGG16~\cite{ref60}, GoogleNet~\cite{ref61}, MobileNet~\cite{ref62}, EfficientNet~\cite{ref63}, ResNet18/50/101~\cite{ref64}, Swin-Transformer~\cite{ref65}, ConvNeXt-V2~\cite{ref66}, and ViT-Base~\cite{ref67}. Results are shown in Fig.~\ref{fig:classification}, with the corresponding numerical results provided in the Appendix.

Across the three FAIR-SAR-2M subsets, two angular settings, and twelve classifier architectures, generated-data augmentation consistently improves classification performance. Improvements are observed in all 72 model--dataset--setting combinations. Averaged over the complete evaluation, augmentation yields absolute gains of approximately 0.24 in ACC and 0.43 in Kappa. The improvements are observed across both CNN- and Transformer-based classifiers, demonstrating that the generated samples provide broadly useful class-discriminative information under limited measured-data supervision.
\begin{figure}[!t] \centering \includegraphics[width=\linewidth]{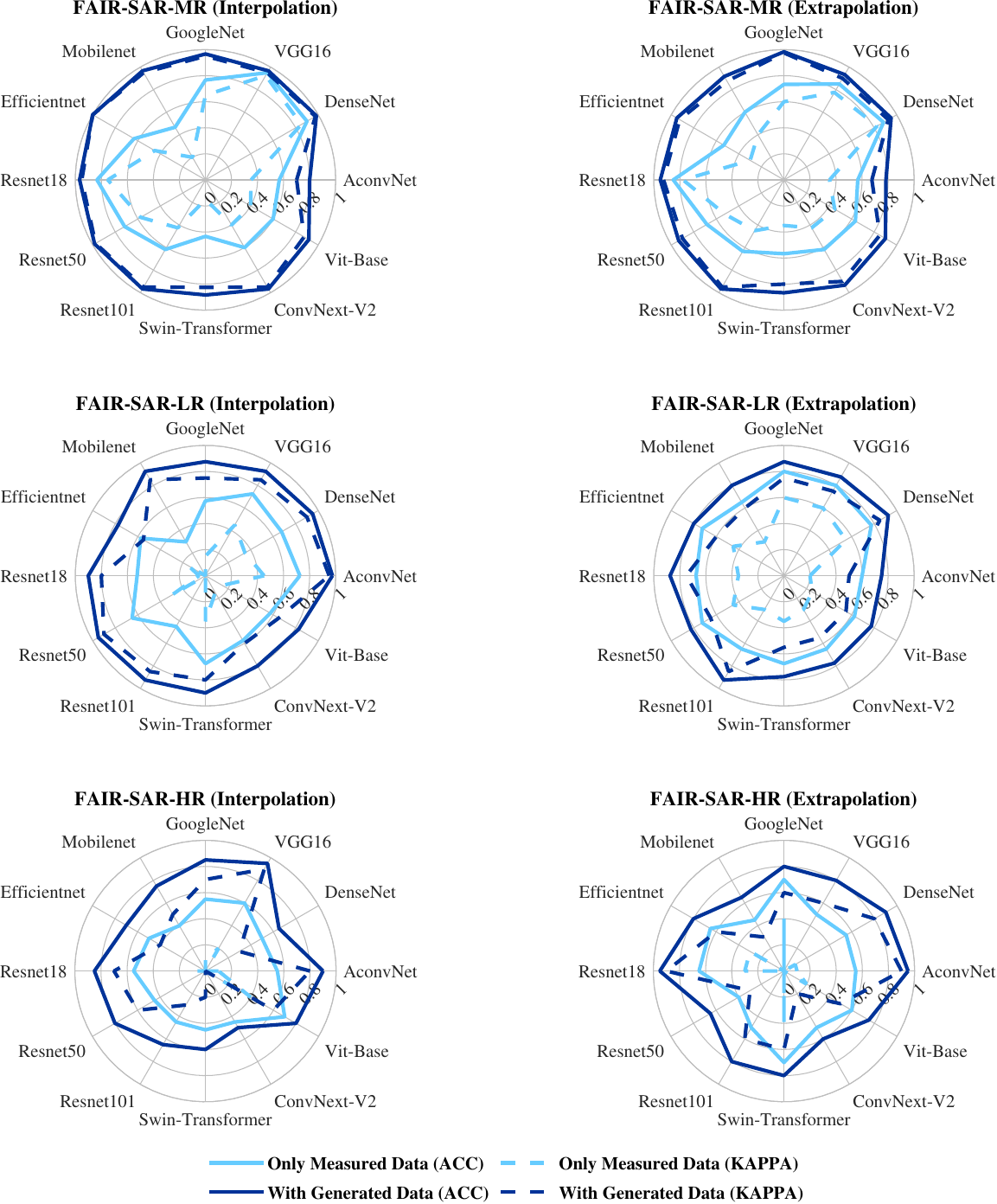} \caption{Classification performance of 12 models on the three FAIR-SAR-2M subsets, with and without generated data augmentation. Measured-only and augmented settings share identical measured training and test splits for each subset; the augmented setting additionally includes generated training samples. Interpolation uses generated samples within the training angle range, whereas extrapolation uses generated samples beyond the training angle range.} \label{fig:classification} \end{figure}
The gains remain consistent across the three resolution domains, although their magnitudes differ with angular setting. FAIR-SAR-LR shows particularly strong improvements under interpolation, with average ACC and Kappa gains of approximately 0.31 and 0.62, respectively. FAIR-SAR-MR achieves substantial improvements under both interpolation and extrapolation, while FAIR-SAR-HR also maintains clear gains across the two settings. These results indicate that FAIR-SAR-2M augmentation remains effective across different spatial resolutions and angular regimes.

Overall, the classification results show that the benefit of FAIR-SAR-2M extends beyond generation quality to downstream recognition. The consistent improvements across datasets, angular settings, and classifier families support its use as an effective augmentation source when measured SAR training samples are limited.

\subsubsection{Detection Results}

We evaluate FAIR-SAR-2M on aircraft detection using six representative models: YOLO12n~\cite{ref69}, YOLO26n~\cite{yolo26_ultralytics}, YOLO26n-obb~\cite{yolo26_ultralytics}, RT-DETR~\cite{ref79}, RF-DETR~\cite{rf-detr}, and RetinaNet~\cite{ref70}. To ensure fair and direct comparability across different detector families, all reported results follow the unified HBB evaluation protocol defined in Sec. V; YOLO26n-OBB predictions are converted to their enclosing HBBs before AP computation. Aircraft targets are selected because their fine-grained categories and highly similar structural appearances make accurate recognition particularly challenging.

\begin{table*}[!t]
\centering
\caption{Comparison of HBB detection performance under different measured-data proportions. The upper panel reports mAP@50 for six detection models, while the lower panel reports standard per-aircraft AP@50 averaged across the six models.}
\label{tab:measured_fraction}
\renewcommand{\arraystretch}{1}
\footnotesize
\setlength{\tabcolsep}{14pt}
\begin{tabular}{l c c c c c}
\toprule
\multicolumn{6}{c}{\textbf{Overall Model Performance}} \\
\midrule
\textbf{Model} & \textbf{100\%} & \textbf{50\%} & \textbf{20\%} & \textbf{10\%} & \textbf{2\%} \\
\midrule

YOLO12n\cite{ref69}
& 0.2620
& 0.1812 (\textbf{$\downarrow$30.86\%})
& 0.1868 (\textbf{$\downarrow$28.71\%})
& 0.1913 (\textbf{$\downarrow$26.97\%})
& 0.1362 (\textbf{$\downarrow$48.01\%}) \\

RT-DETR\cite{ref79}
& 0.2142
& 0.2162 (\textbf{$\uparrow$0.93\%})
& 0.1478 (\textbf{$\downarrow$30.97\%})
& 0.2615 (\textbf{$\uparrow$22.09\%})
& 0.2194 (\textbf{$\uparrow$2.43\%}) \\

RF-DETR\cite{rf-detr}
& 0.3686
& 0.3176 (\textbf{$\downarrow$13.84\%})
& 0.3328 (\textbf{$\downarrow$9.73\%})
& 0.3455 (\textbf{$\downarrow$6.27\%})
& 0.3456 (\textbf{$\downarrow$6.24\%}) \\

YOLO26n\cite{yolo26_ultralytics}
& 0.2476
& 0.2267 (\textbf{$\downarrow$8.45\%})
& 0.2573 (\textbf{$\uparrow$3.91\%})
& 0.2110 (\textbf{$\downarrow$14.80\%})
& 0.2243 (\textbf{$\downarrow$9.42\%}) \\

YOLO26n-obb\cite{yolo26_ultralytics}
& 0.2831
& 0.2465 (\textbf{$\downarrow$12.92\%})
& 0.2847 (\textbf{$\uparrow$0.57\%})
& 0.2932 (\textbf{$\uparrow$3.59\%})
& 0.2716 (\textbf{$\downarrow$4.07\%}) \\

RetinaNet\cite{ref70}
& 0.2175
& 0.2129 (\textbf{$\downarrow$2.09\%})
& 0.1875 (\textbf{$\downarrow$13.79\%})
& 0.1720 (\textbf{$\downarrow$20.89\%})
& 0.1762 (\textbf{$\downarrow$18.98\%}) \\

\midrule
Mean mAP@50
& 0.2655
& 0.2335 (\textbf{$\downarrow$12.05\%})
& 0.2328 (\textbf{$\downarrow$12.31\%})
& 0.2458 (\textbf{$\downarrow$7.43\%})
& 0.2289 (\textbf{$\downarrow$13.79\%}) \\

\midrule
\multicolumn{6}{c}{\textbf{Standard Per-Aircraft AP@50}} \\
\midrule
\textbf{Aircraft Type} & \textbf{100\%} & \textbf{50\%} & \textbf{20\%} & \textbf{10\%} & \textbf{2\%} \\
\midrule

airbus-a220
& 0.3270
& 0.2715 (\textbf{$\downarrow$16.96\%})
& 0.2730 (\textbf{$\downarrow$16.53\%})
& 0.2972 (\textbf{$\downarrow$9.10\%})
& 0.2587 (\textbf{$\downarrow$20.87\%}) \\

airbus-a320
& 0.1531
& 0.1409 (\textbf{$\downarrow$7.94\%})
& 0.1414 (\textbf{$\downarrow$7.62\%})
& 0.1209 (\textbf{$\downarrow$21.05\%})
& 0.1301 (\textbf{$\downarrow$15.03\%}) \\

boeing-767
& 0.3164
& 0.2881 (\textbf{$\downarrow$8.96\%})
& 0.2840 (\textbf{$\downarrow$10.23\%})
& 0.3192 (\textbf{$\uparrow$0.88\%})
& 0.2978 (\textbf{$\downarrow$5.87\%}) \\

\bottomrule
\end{tabular}
\end{table*}
Three aircraft types were selected to examine detection performance as the proportion of measured training data decreases. As shown in Table~\ref{tab:measured_fraction}, FAIR-SAR-2M augmentation allows the six detectors to retain relatively stable performance under substantial measured-data reduction. Using only 10\% of the measured data yields a mean mAP@50 of 0.2458, only 7.43\% below the full-data setting, while retaining 2\% results in a 13.79\% decrease. These results show that FAIR-SAR-2M can effectively supplement scarce measured SAR data.

Specifically, as shown in Table~\ref{tab:measured_fraction}, the effect of reducing measured training data varies noticeably across different aircraft types. When the measured-data proportion is reduced from 100\% to 10\%, the Airbus A220 shows a relatively small performance decrease of 9.10\%, while the Airbus A320 is more sensitive to data reduction, with a 21.05\% drop in AP@50. In contrast, the Boeing 767 remains highly stable under the same setting and even shows a slight improvement of 0.88\% at the 10\% level. These category-specific differences indicate that the benefit of generated-data supplementation depends to some extent on target type, but the overall results still demonstrate that substantial reductions in measured training data can be tolerated for several aircraft categories without causing severe performance degradation.

\begin{figure}[!t]
\centering
\includegraphics[width=0.5\textwidth]{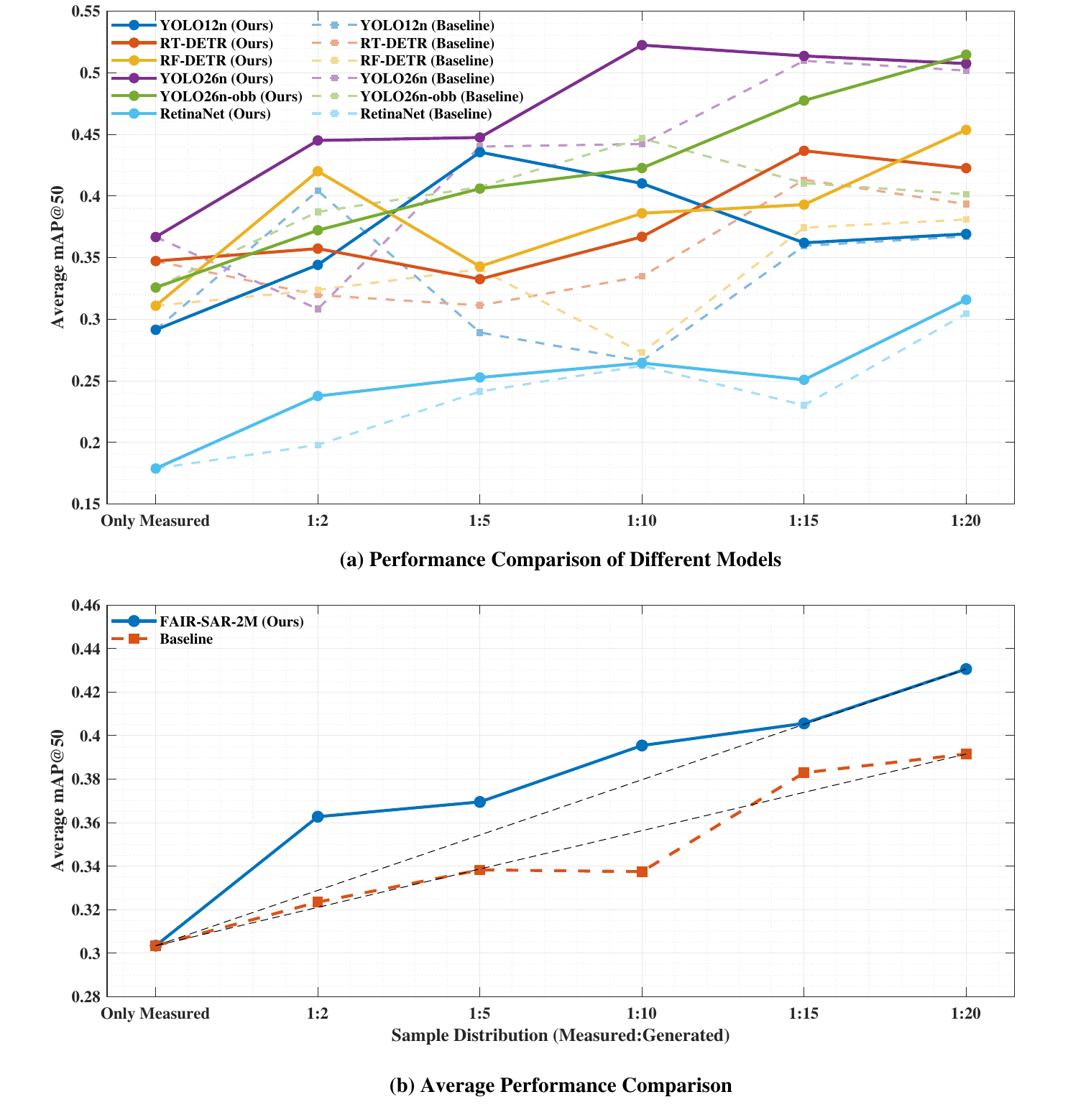}
\caption{Detection performance under different measured-to-generated data ratios. (a) mAP@50 of six detectors with FAIR-SAR-2M and Baseline (SD3.5) augmentation. (b) Mean mAP@50 across the six detectors at each augmentation ratio.}
\label{fig:diff_num}
\end{figure}

Second, we compare FAIR-SAR-2M with SD3.5 on three aircraft types, as shown in Fig.~\ref{fig:diff_num}. Starting from 30 measured samples per category, generated samples are added up to a 1:20 measured-to-generated ratio. The six-model mean mAP@50 increases from 0.3035 to 0.4306, while FAIR-SAR-2M retains an advantage of about 0.039 over SD3.5 at the highest ratio. These results show that FAIR-SAR-2M remains effective under large-scale generated-data augmentation.

Finally, measured samples are restricted to $60^\circ$--$90^\circ$, and generated samples progressively extend the training coverage to all 360 integer-degree bins from $0^\circ$ to $359^\circ$. As shown in Fig.~\ref{fig:diff_angle}(a), partial angular supplementation does not consistently improve all detectors, whereas complete full-angle coverage yields a clear overall gain. The six-model mean mAP@50 increases from 0.0872 to 0.1266, corresponding to an improvement of approximately 45.2\%. This result further highlights the importance of comprehensive angular coverage in addition to simply increasing sample quantity.

To isolate the effect of angular diversity from data quantity, Fig.~\ref{fig:diff_angle}(b) compares narrow-angle training ($60^\circ$--$90^\circ$) with full-aspect training under identical total sample sizes. Full-angle training consistently improves mAP@50 across all six detectors, demonstrating that the performance gain cannot be explained simply by an increase in training volume. Instead, the results indicate that broader and more complete angular observations provide complementary viewpoint information that is beneficial for detection. These findings highlight a key advantage of FAIR-SAR-2M: its full-angle coverage enables generated data to compensate for the limited viewing diversity of measured SAR samples and improves detection robustness across varying observation angles.

\section{Discussion}
\subsection{Research Significance}
\begin{figure*}
\centering
\includegraphics[width=\textwidth]{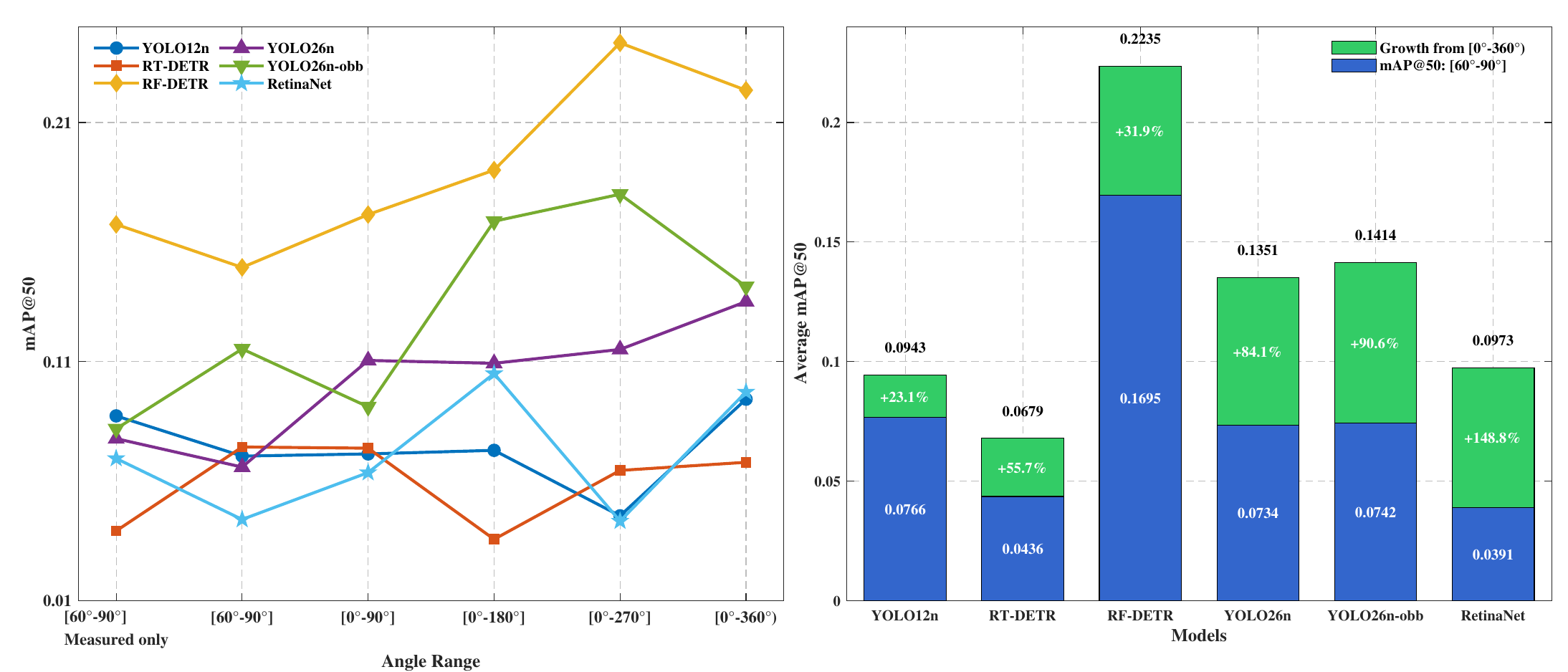}
\caption{Effect of angular coverage on detection performance. (a) mAP@50 of six models when starting from measured-only training within \(60^\circ\)–\(90^\circ\), followed by generated-data augmentation within the same angular interval and progressively expanded angular ranges up to \(0^\circ\)–\(359^\circ\). (b) Comparison between narrow-angle and full-aspect training under identical total sample sizes.}
\label{fig:diff_angle}
\end{figure*}

This study addresses two central challenges in SAR target recognition: the scarcity of angularly complete measured data and the limited use of target-specific scattering information in existing generation methods. FAIR-SAR-2M and SPhy-DiT provide a large-scale measured-generated data foundation and a scattering-conditioned framework for angle-controllable multi-aspect SAR image generation.

The generation results confirm the complementary roles of the proposed
components. As shown in Table~\ref{tab:ablation_combined}, AWAE and PCM respectively improve
angle-dependent representation and local statistical regularization,
while SDAEC consistently benefits the image-free variant, with a
particularly strong contribution under interpolation. These findings are consistent with Table~\ref{tab:angle_combined}, where SPhy-DiT maintains strong performance under both interpolation and extrapolation.

The classification results in Fig.~\ref{fig:classification} further show consistent benefits
of generated-data augmentation across all 72 configurations, spanning
three resolution domains, two angular settings, and both CNN- and
Transformer-based classifiers. This consistency indicates that the
benefit of FAIR-SAR-2M is not tied to a specific classifier family or
spatial resolution.

Table~\ref{tab:measured_fraction} provides similar evidence under measured-data scarcity:
performance remains comparatively stable even after a substantial
reduction in measured training data, although the sensitivity varies
across aircraft categories. This category dependence suggests that
generated augmentation is especially useful as a complement to scarce
measured observations rather than as a uniform replacement for them.

The measured-to-generated ratio experiment in Fig.~\ref{fig:diff_num} further examines whether this benefit persists as generated samples become dominant. At a measured-to-generated ratio of 1:20, FAIR-SAR-2M achieves a six-detector mean mAP@50 of 0.4306 and maintains an advantage of approximately 0.039 over SD3.5. This result indicates that generated samples remain useful even when they substantially outnumber measured observations, supporting large-scale augmentation under limited measured-data conditions.

Angular coverage provides a further insight into why generated data are useful. As shown in Fig.~\ref{fig:diff_angle}(a), full-aspect augmentation increases the six-detector mean mAP@50 from 0.0872 with measured-only $60^\circ$--$90^\circ$ data to 0.1266, corresponding to an improvement of approximately 45.2\%. More importantly, Fig.~\ref{fig:diff_angle}(b) shows that full-angle training remains consistently better under identical total sample sizes. The gain therefore cannot be attributed only to additional training samples; broader angular coverage provides complementary viewpoint information that is absent from narrow-angle measured observations.

Overall, SPhy-DiT and FAIR-SAR-2M provide complementary benefits at both the generation and recognition levels. SPhy-DiT improves the fidelity and angular controllability of multi-aspect SAR generation, while FAIR-SAR-2M translates these capabilities into consistent gains in few-shot classification, data-scarce detection, large-scale augmentation, and full-angle recognition. Together, Tables~\ref{tab:angle_combined}--\ref{tab:measured_fraction} and Figs.~\ref{fig:classification}--\ref{fig:diff_angle} support the practical value of scattering-conditioned generation and comprehensive angular coverage for reducing dependence on costly measured SAR data in downstream ATR tasks.
\subsection{Limitations and Future Work}

SPhy-DiT remains subject to several limitations. First, AWAE and PCM model image-domain scattering responses and local statistical properties rather than performing an explicit electromagnetic inversion. The resulting constraints are therefore physics-informed proxies rather than a complete physical description of SAR scattering. Second, the reference-guided stage requires admissible measured exemplars from the same target category, and its effectiveness may decrease when structurally relevant references are unavailable. Third, although the experiments cover multiple target types, resolutions, and imaging modes, generalization across previously unseen sensors, frequency bands, and acquisition configurations remains to be systematically evaluated.

Future work will investigate more explicit connections between generative representations and SAR imaging physics, reduce the dependence on reference availability, and extend FAIR-SAR-2M toward a broader range of sensors, polarizations, resolutions, and observation conditions.

\section{Conclusion}

This work introduces SPhy-DiT for angle-controllable multi-aspect SAR image generation and FAIR-SAR-2M as a large-scale measured-generated dataset for SAR target recognition. SPhy-DiT combines structured semantic and observation conditions with scattering-informed angle encoding, local statistical regularization, and source-disjoint measured-reference guidance to better preserve aspect-dependent target characteristics. Experiments across multiple target domains and acquisition settings show that the proposed framework achieves more consistent generation quality under both interpolation and extrapolation than the evaluated baselines, demonstrating its effectiveness for angle-controllable multi-aspect SAR synthesis.

The downstream evaluations further show that the generated samples can complement scarce measured observations in both classification and detection. In particular, the controlled angular-coverage experiments demonstrate that the benefit of FAIR-SAR-2M is not limited to increasing training-set size: dense aspect coverage provides additional viewpoint information that improves recognition under limited-view conditions. These findings support measured-generated data construction as a practical direction for reducing the cost and angular sparsity of SAR data acquisition.

% 参考文献部分（放在文档末尾）
\bibliographystyle{IEEEtran}  % 使用IEEE格式样式
\bibliography{reference_new}     % 引用您的bib文件

\begin{thebibliography}{10}
\providecommand{\url}[1]{#1}
\csname url@samestyle\endcsname
\providecommand{\newblock}{\relax}
\providecommand{\bibinfo}[2]{#2}
\providecommand{\BIBentrySTDinterwordspacing}{\spaceskip=0pt\relax}
\providecommand{\BIBentryALTinterwordstretchfactor}{4}
\providecommand{\BIBentryALTinterwordspacing}{\spaceskip=\fontdimen2\font plus
\BIBentryALTinterwordstretchfactor\fontdimen3\font minus
  \fontdimen4\font\relax}
\providecommand{\BIBforeignlanguage}[2]{{%
\expandafter\ifx\csname l@#1\endcsname\relax
\typeout{** WARNING: IEEEtran.bst: No hyphenation pattern has been}%
\typeout{** loaded for the language `#1'. Using the pattern for}%
\typeout{** the default language instead.}%
\else
\language=\csname l@#1\endcsname
\fi
#2}}
\providecommand{\BIBdecl}{\relax}
\BIBdecl

\bibitem{ref1}
M.~Hashemi, E.~Jalilvand, H.~Alemohammad \emph{et~al.}, ``Review of synthetic
  aperture radar with deep learning in agricultural applications,'' \emph{ISPRS
  J. Photogramm. Remote Sens.}, vol. 218, pp. 20--49, 2024.

\bibitem{ref2}
S.~Chaturvedi \emph{et~al.}, ``Study of synthetic aperture radar and automatic
  identification system for ship target detection,'' \emph{J. Ocean Eng. Sci.},
  vol.~4, no.~2, pp. 173--182, 2019.

\bibitem{rgb}
W.~Kang, Y.~Xiang, F.~Wang \emph{et~al.}, ``{CFNet}: A cross fusion network for
  joint land cover classification using optical and {SAR} images,'' \emph{IEEE
  J. Sel. Topics Appl. Earth Observ. Remote Sens.}, vol.~15, pp. 1562--1574,
  2022.

\bibitem{angle1}
O.~Kechagias-Stamatis and N.~Aouf, ``Automatic target recognition on synthetic
  aperture radar imagery: A survey,'' \emph{IEEE Aerosp. Electron. Syst. Mag.},
  vol.~36, no.~3, pp. 56--81, 2021.

\bibitem{angle2}
I.~Walterscheid and A.~Brenner, ``Multistatic and multi-aspect {SAR} data
  acquisition to improve image interpretation,'' in \emph{Proc. IEEE Int.
  Geosci. Remote Sens. Symp.}, 2013, pp. 4194--4197.

\bibitem{8207785}
J.~Pei, Y.~Huang, W.~Huo \emph{et~al.}, ``{SAR} automatic target recognition
  based on multiview deep learning framework,'' \emph{IEEE Trans. Geosci.
  Remote Sens.}, vol.~56, no.~4, pp. 2196--2210, 2018.

\bibitem{Wang2021MultiviewAttention}
C.~Wang, X.~Liu, J.~Pei \emph{et~al.}, ``Multiview attention cnn-lstm network
  for sar automatic target recognition,'' \emph{IEEE J. Sel. Top. Appl. Earth
  Obs. Remote Sens.}, vol.~14, pp. 12\,504--12\,513, 2021.

\bibitem{Zhang2024AdaptiveMultiview}
R.~Zhang, Y.~Duan, J.~Zhang \emph{et~al.}, ``An adaptive multiview sar
  automatic target recognition network based on image attention,'' \emph{IEEE
  J. Sel. Top. Appl. Earth Obs. Remote Sens.}, vol.~17, pp. 13\,634--13\,645,
  2024.

\bibitem{8864096}
Y.~Wei, Y.~Li, X.~Chen \emph{et~al.}, ``Multi-angle sar sparse image
  reconstruction with improved attributed scattering model,'' \emph{IEEE
  Geosci. Remote Sens. Lett.}, vol.~17, no.~7, pp. 1188--1192, 2020.

\bibitem{Pulella2024Generalization}
A.~Pulella, F.~Sica, C.~V. Lopez \emph{et~al.}, ``Generalization in deep
  learning-based aircraft classification for sar imagery,'' \emph{ISPRS J.
  Photogramm. Remote Sens.}, vol. 218, pp. 312--323, 2024.

\bibitem{Zhang2024OptimalAzimuth}
L.~Zhang, X.~Leng, S.~Feng \emph{et~al.}, ``Optimal azimuth angle selection for
  limited sar vehicle target recognition,'' \emph{Int. J. Appl. Earth Obs.
  Geoinf.}, vol. 128, p. 103707, 2024.

\bibitem{Sun2024IntegratedGeometric}
X.~Sun, X.~Li, D.~Xiang, and C.~Hu, ``Sar vehicle image generation with
  integrated deep imaging geometric information,'' \emph{Int. J. Appl. Earth
  Obs. Geoinf.}, vol. 132, p. 104028, 2024.

\bibitem{Hu2024TandemSAR}
F.~Hu, F.~Xu, R.~Wang, X.~Qiu, C.~Ding, and Y.~Jin, ``Conceptual study and
  performance analysis of tandem multi-antenna spaceborne sar interferometry,''
  \emph{Journal of Remote Sensing}, vol.~4, p. 0137, 2024.

\bibitem{ref38}
G.~Li, J.~Wang, C.~Zhang \emph{et~al.}, ``Review of {SAR} image simulation
  methods,'' \emph{Comput. Eng. Appl.}, vol.~57, no.~15, pp. 62--72, 2021.

\bibitem{simulate1}
S.~Niu, X.~Qiu, B.~Lei \emph{et~al.}, ``Parameter extraction based on deep
  neural network for {SAR} target simulation,'' \emph{IEEE Trans. Geosci.
  Remote Sens.}, vol.~58, no.~7, pp. 4901--4914, 2020.

\bibitem{simulation1}
J.~Wang, H.~Sun, T.~Tang \emph{et~al.}, ``Leveraging visual language model and
  generative diffusion model for zero-shot {SAR} target recognition,''
  \emph{Remote Sens.}, vol.~16, no.~16, p. 2927, 2024.

\bibitem{simulation2}
Y.~Shi, L.~Du, L.~Chen \emph{et~al.}, ``Unsupervised domain adaptation for
  {SAR} target classification based on domain- and class-level alignment: From
  simulated to real data,'' \emph{ISPRS J. Photogramm. Remote Sens.}, vol. 207,
  pp. 1--13, 2024.

\bibitem{simulation3}
J.~Luan, J.~Ding, and Y.~Zhang, ``Unsupervised cross-domain radar target
  recognition using multilevel alignment,'' \emph{IEEE Trans. Radar Syst.},
  vol.~3, pp. 630--644, 2025.

\bibitem{simulation4}
S.~Luo, Z.~Liu, and X.~Li, ``Domain adaptation with deep feature clustering for
  pseudo-label denoising in heterogeneous {SAR} image classification,''
  \emph{Appl. Geophys.}, vol.~22, pp. 944--956, 2025.

\bibitem{Ezaki2024EvaluationSimulatedSAR}
Y.~Ezaki, C.~Ho, B.~Adriano \emph{et~al.}, ``Evaluation of simulated sar images
  for building damage classification,'' \emph{IEEE Geosci. Remote Sens. Lett.},
  vol.~22, pp. 1--5, 2025.

\bibitem{He2024SARSeaSurfaceSim}
Y.~He, L.~Xu, J.~Huo \emph{et~al.}, ``A synthetic aperture radar imaging
  simulation method for sea surface scenes combined with electromagnetic
  scattering characteristics,'' \emph{Remote Sens.}, vol.~16, no.~17, p. 3335,
  2024.

\bibitem{ref75}
{Air Force Research Laboratory}, ``The air force moving and stationary target
  recognition database,''
  \url{https://www.sdms.afrl.af.mil/index.php?collection=mstar}, 1999.

\bibitem{ref73}
Z.~Wang, Y.~Kang, X.~Zeng \emph{et~al.}, ``{SAR-AIRcraft-1.0}: A
  high-resolution {SAR} aircraft detection and recognition dataset,'' \emph{J.
  Radars}, vol.~12, no.~4, pp. 906--922, 2023.

\bibitem{ref45}
B.~Li, B.~Liu, L.~Huang \emph{et~al.}, ``{OpenSARShip} 2.0: A large-volume
  dataset for deeper interpretation of ship targets in sentinel-1 imagery,'' in
  \emph{Proc. {SAR} Big Data Era: Models, Methods Appl.}, 2017, pp. 1--5.

\bibitem{ref55}
J.~Chen, Z.~Huang, R.~Xia \emph{et~al.}, ``Large-scale multi-class {SAR} image
  target detection dataset-1.0,'' Journal of Radars, 2022, [Online]. Available:
  https://radars.ac.cn/web/data/getData?dataType=MSAR.

\bibitem{refHR4S}
M.~Bao, J.~Zhang, J.~Meng \emph{et~al.}, ``Construction and feature analysis of
  high resolution {SAR} ship sample set,'' \emph{Chin. J. Radio Sci.}, vol.~34,
  no.~6, pp. 789--797, 2019, (in Chinese).

\bibitem{ref54}
Y.~Wang, C.~Wang, H.~Zhang \emph{et~al.}, ``A {SAR} dataset of ship detection
  for deep learning under complex backgrounds,'' \emph{Remote Sens.}, vol.~11,
  no.~7, p. 765, 2019.

\bibitem{ref56}
Y.~Li, X.~Wang, Z.~Zhang \emph{et~al.}, ``{SARDet-100K}: Towards open-source
  benchmark and toolkit for large-scale {SAR} object detection,'' in
  \emph{Proc. Adv. Neural Inf. Process. Syst.}, vol.~37, 2024, pp.
  128\,430--128\,461.

\bibitem{ref51}
D.~Zhu, Z.~Geng, X.~Yu \emph{et~al.}, ``{SAR} database construction for ground
  targets at multiple angles and target recognition method,'' \emph{J. Nanjing
  Univ. Aeronaut. Astronaut.}, vol.~54, no.~5, pp. 985--994, 2022, (in
  Chinese).

\bibitem{ref76}
Y.~Liu \emph{et~al.}, ``{ATRNet-STAR}: A large dataset and benchmark toward
  remote sensing object recognition in the wild,'' \emph{IEEE Trans. Pattern
  Anal. Mach. Intell.}, vol.~48, no.~6, pp. 6735--6753, 2026.

\bibitem{ref3}
I.~Goodfellow, J.~Pouget-Abadie, M.~Mirza \emph{et~al.}, ``Generative
  adversarial nets,'' in \emph{Proc. Adv. Neural Inf. Process. Syst.}, 2014,
  pp. 2672--2680.

\bibitem{ref18}
J.~Ho, A.~Jain, and P.~Abbeel, ``Denoising diffusion probabilistic models,'' in
  \emph{Proc. Adv. Neural Inf. Process. Syst.}, vol.~33, 2020, pp. 6840--6851.

\bibitem{ref4}
Y.~Song, Q.~Zhou, W.~Yang \emph{et~al.}, ``Multi-view {HRRP} generation with
  aspect-directed attention {GAN},'' \emph{IEEE J. Sel. Topics Appl. Earth
  Observ. Remote Sens.}, vol.~15, pp. 7643--7656, 2022.

\bibitem{ref5}
Y.~Song, Y.~Li, Y.~Wang \emph{et~al.}, ``Data augmentation for imbalanced
  {HRRP} recognition using deep convolutional generative adversarial network,''
  \emph{IEEE Access}, vol.~8, pp. 201\,686--201\,695, 2020.

\bibitem{ref20}
A.~Nichol, P.~Dhariwal, A.~Ramesh \emph{et~al.}, ``{GLIDE}: Towards
  photorealistic image generation and editing with text-guided diffusion
  models,'' in \emph{Proc. Int. Conf. Mach. Learn.}, vol. 162, 2022, pp.
  16\,784--16\,804.

\bibitem{ref21}
A.~Ramesh, P.~Dhariwal, A.~Nichol \emph{et~al.}, ``Hierarchical
  text-conditional image generation with clip latents,'' \emph{arXiv preprint
  arXiv:2204.06125}, 2022.

\bibitem{ref22}
R.~Rombach, A.~Blattmann, D.~Lorenz \emph{et~al.}, ``High-resolution image
  synthesis with latent diffusion models,'' in \emph{Proc. IEEE/CVF Conf.
  Comput. Vis. Pattern Recognit.}, 2022, pp. 10\,684--10\,695.

\bibitem{ref23}
C.~Saharia, W.~Chan, S.~Saxena \emph{et~al.}, ``Photorealistic text-to-image
  diffusion models with deep language understanding,'' in \emph{Proc. Adv.
  Neural Inf. Process. Syst.}, vol.~35, 2022, pp. 36\,479--36\,494.

\bibitem{ref6}
J.~Oh and M.~Kim, ``{PeaceGAN}: A {GAN}-based multi-task learning method for
  {SAR} target image generation with a pose estimator and an auxiliary
  classifier,'' \emph{Remote Sens.}, vol.~13, no.~19, p. 3939, 2021.

\bibitem{ref7}
J.~Guo, J.~Lei, W.~Li \emph{et~al.}, ``Synthetic aperture radar image synthesis
  by using generative adversarial nets,'' \emph{IEEE Geosci. Remote Sens.
  Lett.}, vol.~14, no.~7, pp. 1111--1115, 2017.

\bibitem{ref8}
X.~Shi, M.~Xing, J.~Zhang \emph{et~al.}, ``{ISAGAN}: A high-fidelity
  full-azimuth {SAR} image generation method,'' in \emph{Proc. 3rd China Int.
  {SAR} Symp.}, 2022, pp. 1--4.

\bibitem{ref9}
Q.~Song, F.~Xu, X.~Zhu \emph{et~al.}, ``Learning to generate {SAR} images with
  adversarial autoencoder,'' \emph{IEEE Trans. Geosci. Remote Sens.}, vol.~60,
  pp. 1--15, 2022.

\bibitem{ref10}
R.~Wang, H.~Zhang, B.~Han \emph{et~al.}, ``Multiangle {SAR} dataset
  construction of aircraft targets based on angle interpolation simulation,''
  \emph{J. Radars}, vol.~11, no.~4, pp. 637--651, 2022.

\bibitem{ref11}
X.~Zhang, Y.~Zhuang, Q.~Guo, H.~Yang, X.~Qian, G.~Cheng, J.~Han, and Z.~Huang,
  ``$\phi$-{GAN}: Physics-inspired {GAN} for generating {SAR} images under
  limited data,'' in \emph{Proc. IEEE/CVF Int. Conf. Comput. Vis.}, 2025, pp.
  29\,075--29\,085.

\bibitem{ref12}
Y.~Giry-Fouquet, A.~Baussard, C.~Enderli \emph{et~al.}, ``{SAR} image synthesis
  with {GAN} and continuous aspect angle and class constraints,'' in
  \emph{Proc. 14th Eur. Conf. Synthetic Aperture Radar}, 2022, pp. 1--6.

\bibitem{ref13}
Y.~Sun, X.~Wang, Z.~Zhang \emph{et~al.}, ``Attribute-guided generative
  adversarial network with improved episode training strategy for few-shot
  {SAR} image generation,'' \emph{IEEE J. Sel. Topics Appl. Earth Observ.
  Remote Sens.}, vol.~16, pp. 1785--1801, 2023.

\bibitem{ref14}
Z.~Qu, G.~Fan, Z.~Zhao \emph{et~al.}, ``Synthetic aperture radar ground target
  image generation based on improved {W}asserstein generative adversarial
  networks with gradient penalty,'' \emph{J. Appl. Remote Sens.}, vol.~17,
  no.~3, p. 036501, 2023.

\bibitem{ref25}
X.~Bai, X.~Pu, and F.~Xu, ``Conditional diffusion for {SAR} to optical image
  translation,'' \emph{IEEE Geosci. Remote Sens. Lett.}, vol.~21, pp. 1--5,
  2024.

\bibitem{ref26}
M.~Perera, N.~Nair, W.~Bandara \emph{et~al.}, ``{SAR} despeckling using a
  denoising diffusion probabilistic model,'' \emph{IEEE Geosci. Remote Sens.
  Lett.}, vol.~20, pp. 1--5, 2023.

\bibitem{ref27}
D.~Qosja, S.~Wagner, and D.~O'Hagan, ``{SAR} image synthesis with diffusion
  models,'' in \emph{Proc. IEEE Radar Conf.}, 2024, pp. 1--6.

\bibitem{ref28}
W.~Peebles and S.~Xie, ``Scalable diffusion models with transformers,'' in
  \emph{Proc. IEEE/CVF Int. Conf. Comput. Vis.}, 2023, pp. 4172--4182.

\bibitem{ref32}
Q.~Guo, H.~Xu, and F.~Xu, ``Causal adversarial autoencoder for disentangled
  {SAR} image representation and few-shot target recognition,'' \emph{IEEE
  Trans. Geosci. Remote Sens.}, vol.~61, pp. 1--14, 2023.

\bibitem{sarmae}
D.~Liu, D.~Wang, H.~Wang \emph{et~al.}, ``Sarmae: Masked autoencoder for sar
  representation learning,'' \emph{arXiv preprint arXiv:2512.16635}, 2025.

\bibitem{Wang2024Few-shot}
Z.~Wang, Y.~Li, R.~Zhang \emph{et~al.}, ``Few-shot sar image classification: a
  survey,'' \emph{J. Image Graph.}, vol.~29, no.~7, pp. 1902--1920, 2024.

\bibitem{11174952}
L.~Liao, G.~Zhang, Z.~Liu, and Y.~Shi, ``Complex-valued conditional diffusion
  model with physical scattering information for {SAR} image target
  recognition,'' \emph{IEEE J. Sel. Topics Appl. Earth Observ. Remote Sens.},
  vol.~19, pp. 16\,580--16\,595, 2026.

\bibitem{rs17223763}
Y.~Cui, Z.~Liu, L.~Ruan \emph{et~al.}, ``An azimuth-continuously controllable
  sar image generation algorithm based on gan,'' \emph{Remote Sens.}, vol.~17,
  no.~22, p. 3763, 2025.

\bibitem{hungry}
J.~Cao, Y.~Zhang, Y.~You \emph{et~al.}, ``Target recognition method based on
  graph structure perception of invariant features for sar images,'' \emph{J.
  Radars}, vol.~14, no.~2, pp. 366--388, 2025.

\bibitem{10382565}
Z.~Xiao, G.~Zhang, and Q.~Dai, ``Multiview features centers sample expansion
  for sar image classification,'' \emph{IEEE Geosci. Remote Sens. Lett.},
  vol.~21, pp. 1--5, 2024.

\bibitem{1}
Q.~He, L.~Zhao, K.~Ji, and G.~Kuang, ``Research progress of deep learning
  technology for imaging parameter sensitivity of {SAR} target recognition,''
  \emph{J. Electron. Inf. Technol.}, vol.~46, no.~10, pp. 3827--3848, 2024.

\bibitem{ref30}
C.~Cao, Z.~Cao, and Z.~Cui, ``{LDGAN}: A synthetic aperture radar image
  generation method for automatic target recognition,'' \emph{IEEE Trans.
  Geosci. Remote Sens.}, vol.~58, no.~5, pp. 3495--3508, 2020.

\bibitem{ref31}
S.~Du, J.~Hong, Y.~Wang \emph{et~al.}, ``A high-quality multicategory {SAR}
  images generation method with multiconstraint {GAN} for {ATR},'' \emph{IEEE
  Geosci. Remote Sens. Lett.}, vol.~19, pp. 1--5, 2022.

\bibitem{ref33}
J.~Qin, Z.~Liu, L.~Ran \emph{et~al.}, ``A target {SAR} image expansion method
  based on conditional {W}asserstein deep convolutional {GAN} for automatic
  target recognition,'' \emph{IEEE J. Sel. Topics Appl. Earth Observ. Remote
  Sens.}, vol.~15, pp. 7153--7170, 2022.

\bibitem{ref35}
J.~Liu, Z.~Yuan, Z.~Pan \emph{et~al.}, ``Diffusion model with detail complement
  for super-resolution of remote sensing,'' \emph{Remote Sens.}, vol.~14,
  no.~19, p. 4834, 2022.

\bibitem{ref36}
J.~Qin, B.~Zou, L.~Zhang \emph{et~al.}, ``{SAR}-to-optical image translation
  using conditional denoising diffusion probabilistic models,'' in \emph{Proc.
  Int. Radar Conf.}, 2024, pp. 1--5.

\bibitem{ref24}
X.~Zhang, Y.~Wang, Z.~Li \emph{et~al.}, ``{Ship-Go}: {SAR} ship images
  inpainting via instance-to-image generative diffusion models,'' \emph{ISPRS
  J. Photogramm. Remote Sens.}, vol. 207, pp. 203--217, 2024.

\bibitem{ref37}
Z.~Chen, X.~Bi, M.~Dai \emph{et~al.}, ``High-quality {SAR} ship image
  generation via physically-guided diffusion models,'' in \emph{Proc. 4th Int.
  Symp. Robot., Artif. Intell. Inf. Eng.}, 2025, pp. 12--16.

\bibitem{ref53}
Y.~Wu, Y.~Suo, Q.~Meng \emph{et~al.}, ``{FAIR-CSAR}: A benchmark dataset for
  fine-grained object detection and recognition based on single-look complex
  {SAR} images,'' \emph{IEEE Trans. Geosci. Remote Sens.}, vol.~63, pp. 1--22,
  2025.

\bibitem{ref57}
Q.~Zhao, H.~Zhang, G.~Wang \emph{et~al.}, ``Irregular tessellation and
  statistical modeling based regionalized segmentation for {SAR} intensity
  image,'' \emph{Remote Sens.}, vol.~12, no.~5, p. 753, 2020.

\bibitem{ref46}
M.~Heusel, H.~Ramsauer, T.~Unterthiner \emph{et~al.}, ``{GAN}s trained by a two
  time-scale update rule converge to a local {N}ash equilibrium,'' in
  \emph{Proc. Adv. Neural Inf. Process. Syst.}, vol.~30, 2017, pp. 6629--6640.

\bibitem{ref47}
M.~Bi{\'n}kowski, D.~Sutherland, M.~Arbel \emph{et~al.}, ``Demystifying {MMD}
  {GAN}s,'' in \emph{Proc. Int. Conf. Learn. Representations}, 2018.

\bibitem{ref48}
Z.~Wang, A.~Bovik, H.~Sheikh \emph{et~al.}, ``Image quality assessment: From
  error visibility to structural similarity,'' \emph{IEEE Trans. Image
  Process.}, vol.~13, no.~4, pp. 600--612, 2004.

\bibitem{ref49}
Z.~Wang, E.~Simoncelli, and A.~Bovik, ``Multiscale structural similarity for
  image quality assessment,'' in \emph{Proc. Asilomar Conf. Signals, Syst.,
  Comput.}, vol.~2, 2003, pp. 1398--1402.

\bibitem{ref29}
P.~Esser \emph{et~al.}, ``Scaling rectified flow transformers for
  high-resolution image synthesis,'' in \emph{Proc. Int. Conf. Mach. Learn.},
  vol. 235, 2024, pp. 12\,606--12\,633.

\bibitem{ref77}
S.~Khanna \emph{et~al.}, ``Diffusionsat: A generative foundation model for
  satellite imagery,'' in \emph{Proc. Int. Conf. Learn. Representations}, 2024.

\bibitem{ref52}
A.~Sauer, D.~Lorenz, A.~Blattmann \emph{et~al.}, ``Adversarial diffusion
  distillation,'' in \emph{Proc. Eur. Conf. Comput. Vis.}, 2024, pp. 87--103.

\bibitem{ref78}
C.~Liu, K.~Chen, R.~Zhao \emph{et~al.}, ``Text2earth: Unlocking text-driven
  remote sensing image generation with a large-scale dataset and a foundation
  model,'' \emph{IEEE Geosci. Remote Sens. Mag.}, vol.~13, no.~3, pp. 238--259,
  2025.

\bibitem{ref58}
S.~Chen, H.~Wang, F.~Xu, and Y.-Q. Jin, ``Target classification using the deep
  convolutional networks for {SAR} images,'' \emph{IEEE Trans. Geosci. Remote
  Sens.}, vol.~54, no.~8, pp. 4806--4817, 2016.

\bibitem{ref59}
G.~Huang, Z.~Liu, L.~V.~D. Maaten \emph{et~al.}, ``Densely connected
  convolutional networks,'' in \emph{Proc. IEEE/CVF Conf. Comput. Vis. Pattern
  Recognit.}, 2017, pp. 2261--2269.

\bibitem{ref60}
K.~Simonyan and A.~Zisserman, ``Very deep convolutional networks for
  large-scale image recognition,'' in \emph{Proc. Int. Conf. Learn.
  Representations}, 2015.

\bibitem{ref61}
C.~Szegedy \emph{et~al.}, ``Going deeper with convolutions,'' in \emph{Proc.
  IEEE/CVF Conf. Comput. Vis. Pattern Recognit.}, 2015, pp. 1--9.

\bibitem{ref62}
M.~Sandler, A.~Howard, M.~Zhu \emph{et~al.}, ``{MobileNetV2}: Inverted
  residuals and linear bottlenecks,'' in \emph{Proc. IEEE/CVF Conf. Comput.
  Vis. Pattern Recognit.}, 2018, pp. 4510--4520.

\bibitem{ref63}
M.~Tan and Q.~Le, ``{EfficientNet}: Rethinking model scaling for convolutional
  neural networks,'' in \emph{Proc. Int. Conf. Mach. Learn.}, 2019, pp.
  6105--6114.

\bibitem{ref64}
K.~He, X.~Zhang, S.~Ren \emph{et~al.}, ``Deep residual learning for image
  recognition,'' in \emph{Proc. IEEE/CVF Conf. Comput. Vis. Pattern Recognit.},
  2016, pp. 770--778.

\bibitem{ref65}
Z.~Liu \emph{et~al.}, ``{Swin Transformer}: Hierarchical vision transformer
  using shifted windows,'' in \emph{Proc. IEEE/CVF Int. Conf. Comput. Vis.},
  2021, pp. 10\,012--10\,022.

\bibitem{ref66}
S.~Woo, J.~Park, J.~Lee \emph{et~al.}, ``{ConvNeXt V2}: Co-designing and
  scaling convnets with masked autoencoders,'' in \emph{Proc. IEEE/CVF Conf.
  Comput. Vis. Pattern Recognit.}, 2023, pp. 16\,133--16\,142.

\bibitem{ref67}
A.~Dosovitskiy \emph{et~al.}, ``An image is worth 16x16 words: Transformers for
  image recognition at scale,'' in \emph{Proc. Int. Conf. Learn.
  Representations}, 2021.

\bibitem{ref69}
Y.~Tian, Q.~Ye, and D.~Doermann, ``{YOLO12}: Attention-centric real-time object
  detectors,'' \emph{arXiv preprint arXiv:2502.12524}, 2025.

\bibitem{yolo26_ultralytics}
G.~Jocher and J.~Qiu, ``Ultralytics yolo26,''
  \url{https://github.com/ultralytics/ultralytics}, 2026.

\bibitem{ref79}
Y.~Zhao, W.~Lv, S.~Xu \emph{et~al.}, ``{DETRs} beat {YOLOs} on real-time object
  detection,'' in \emph{Proc. IEEE/CVF Conf. Comput. Vis. Pattern Recognit.},
  2024, pp. 16\,965--16\,974.

\bibitem{rf-detr}
I.~Robinson, P.~Robicheaux, M.~Popov \emph{et~al.}, ``{RF-DETR}: Neural
  architecture search for real-time detection transformers,''
  \url{https://arxiv.org/abs/2511.09554}, 2025, arXiv preprint
  arXiv:2511.09554.

\bibitem{ref70}
T.~Lin, P.~Goyal, R.~Girshick \emph{et~al.}, ``Focal loss for dense object
  detection,'' in \emph{Proc. IEEE/CVF Int. Conf. Comput. Vis.}, 2017, pp.
  2999--3007.

\end{thebibliography}

\end{document}